\documentclass{article}
\newif\ifauthorcopy
\authorcopytrue
\usepackage[T1]{fontenc}
\usepackage{microtype,graphicx,booktabs,tabularx}
\usepackage{tikz}
\usetikzlibrary{arrows.meta,positioning}
\usepackage[hyperfootnotes=false]{hyperref}

\ifauthorcopy
  \usepackage[preprint]{icml2027}
\else
  \usepackage{icml2027}
\fi
\usepackage{amsmath,amssymb,mathtools,amsthm}
\usepackage{needspace,xurl}
\input{glyphtounicode}
\newtheorem{theorem}{Theorem}[section]
\newtheorem{proposition}[theorem]{Proposition}
\newtheorem{corollary}[theorem]{Corollary}
\newtheorem{lemma}[theorem]{Lemma}
\theoremstyle{remark}
\newtheorem{remark}[theorem]{Remark}
\numberwithin{equation}{section}
\newcommand{\keepheading}{\Needspace{4\baselineskip}}
\AddToHook{env/theorem/before}{\keepheading}
\AddToHook{env/proposition/before}{\keepheading}
\AddToHook{env/corollary/before}{\keepheading}
\AddToHook{env/lemma/before}{\keepheading}
\AddToHook{env/proof/before}{\Needspace{3\baselineskip}}
\allowdisplaybreaks[1]
\DeclarePairedDelimiter{\norm}{\lVert}{\rVert}
\DeclarePairedDelimiterX{\anglep}[2]{\langle}{\rangle}{#1,#2}
\newcommand{\ind}{\mathbf{1}}
\newcommand{\contact}[1]{\mbox{\href{mailto:#1}{#1}}}
\definecolor{deep}{HTML}{135869}
\definecolor{cool}{HTML}{224C82}
\definecolor{warm}{HTML}{92391E}

\icmltitlerunning{Local Attraction to Every Effective Width in Shallow ReLU Regression}
\usepackage{bookmark}
\bookmarksetup{numbered,open,openlevel=1}

\makeatletter
\newcommand{\outlineat}[2]{\bookmark[dest=\@currentHref,level=#1]{#2}}
\makeatother

\ifauthorcopy\hypersetup{pdfsubject={Preprint}}\fi
\begin{document}
\twocolumn[
  \icmltitle{Local Attraction to Every Effective Width in Shallow ReLU Regression}
  \icmlsetsymbol{first}{*}
  \icmlsetsymbol{second}{\textdagger}
  \begin{icmlauthorlist}
    \icmlauthor{Lei Huang}{first,davis}
    \icmlauthor{Lingyou Pang}{first,hopkins}
    \icmlauthor{Tianyu Wang}{second,amazon}
    \icmlauthor{Jianyu Lin}{second,hopkins}
  \end{icmlauthorlist}
  \icmlaffiliation{davis}{Department of Statistics and Data Science, University of California, Davis}
  \icmlaffiliation{hopkins}{Department of Applied Mathematics and Statistics, Johns Hopkins University}
  \icmlaffiliation{amazon}{Amazon}
  \icmlcorrespondingauthor{The authors}{\contact{lllhuang@ucdavis.edu},
    \contact{lpang7@jh.edu}, \contact{timmwang@amazon.com}, \contact{jlin153@jh.edu}}
  \icmlkeywords{Shallow ReLU networks, population risk, gradient flow, local minima, Hessian conditioning}
  \vskip 0.3in
]
\printAffiliationsAndNotice{%
  \raggedright
  \textsuperscript{*}Equal contribution and shared first authorship.
  \textsuperscript{\textdagger}Equal contribution and shared second authorship. }

\begin{abstract}
How many distinct break planes can training select if every ReLU unit stays active?
We construct a single strongly convex polynomial target on a three-dimensional box for which every effective width from $1$ to $m$ is locally attracting in a shallow network of width $m$.
With uniform inputs, trainable biases and signed output weights, population gradient flow and full-batch gradient descent can reach each prescribed allocation of units to planes from an open set of initial parameters with distinct directions.
These uniformly suboptimal minima occupy at least $2^{m-1}$ connected components even after removing permutations and positive rescalings, yet stationary paths at fixed effective width join different allocations without changing the predictor.
The key is that separating two copies of a unit can lower the loss when both weights are positive but raises it for our signed splits.
Within this family, the best condition number on the positive Hessian spectrum grows as the fourth power of the effective width.
\end{abstract}

\section{Introduction}
\outlineat{1}{\thesection. Introduction}
\label{sec:introduction}
Consider a network with three ReLU units and a predictor with two bends, on planes $P$ and $Q$.
Two units could implement the bend at $P$ and one the bend at $Q$.
They could just as well divide the work the other way around.
The two networks make identical predictions on every input.
Would training from slightly different initial directions return to either configuration?
If it did, could one configuration be continuously deformed into the other while remaining a local minimum?

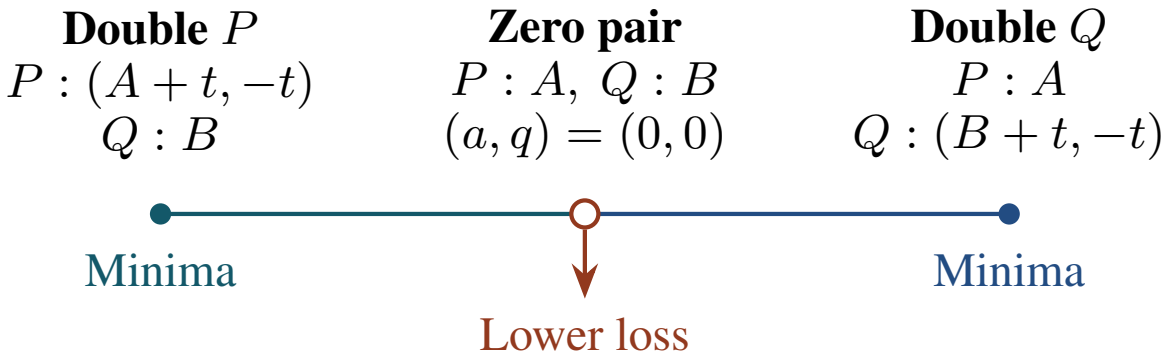
\begin{figure}[t]
  \centering
  \begin{tikzpicture}[font=\footnotesize,
      state/.style={align=center,above=1em,inner sep=0pt}]
    \coordinate (O) at (0,0);
    \coordinate[left=.34\linewidth of O] (P);
    \coordinate[right=.34\linewidth of O] (Q);
    \node[state] at (P) {\textbf{Double $P$}\\$P:(A+t,-t)$\\$Q:B$};
    \node[state] at (O) {\textbf{Zero pair}\\$P:A,\ Q:B$\\$(a,q)=(0,0)$};
    \node[state] at (Q) {\textbf{Double $Q$}\\$P:A$\\$Q:(B+t,-t)$};
    \draw[deep,thick] (P) -- (O);
    \draw[cool,thick] (O) -- (Q);
    \fill[deep] (P) circle (2pt);
    \fill[cool] (Q) circle (2pt);
    \node[below=.4em of P,deep] {Minima};
    \node[below=.4em of Q,cool] {Minima};
    \node[draw=warm,thick,fill=white,circle,inner sep=1.8pt] (gap) at (O) {};
    \node[below=1.3em of gap,warm] (loss) {Lower loss};
    \draw[warm,thick,-{Stealth}] (gap) -- (loss);
  \end{tikzpicture}
  \caption{One predictor, two components. With unit-norm affine forms, the two bends have amplitudes $A,B>0$.
  Decrease $t>0$ to zero on the left and increase it on the right, balancing each unit's two factors.
  Every point on the horizontal path is stationary. The open circle alone admits nearby descent.}
  \label{fig:split-path}
\end{figure}

Both configurations attract open sets of initializations in our example, and they lie in different connected components of the local minima.
Figure~\ref{fig:split-path} illustrates why one can miss the separation by plotting the loss along an interpolating path.
An extra unit can shrink to zero on $P$ and grow back on $Q$.
The loss stays constant, even though at the instant the unit vanishes, a small move \emph{off} that path lowers the loss.
Proving that every route through local minima fails requires a further argument about the entire minimum set.

At width three, this phenomenon already has a numerical signature.
There is one allocation to a single plane, two allocations to two specified planes, and one allocation to three planes.
These four allocations give four distinct components even after we remove labels and scale symmetries.
Two of the four compute exactly the same function.
At width $m$ the same counting argument yields at least $2^{m-1}$ components.

This distinction matters when interpreting width.
Counting trainable units gives an upper bound on the number of break planes.
Counting active units still cannot tell us how many different planes training will select.
A third count, the number of connected components of local minima, can be large even among parameters that realize a single predictor.
We separate all three quantities on the same target.

\paragraph{What widening alone leaves open.}
A fixed target can admit spurious minima at arbitrarily large widths.
For example, \citet[Theorem~1.1 and Eq.~(4.4)]{ibragimov} construct a Lipschitz target with a prescribed risk gap and many suboptimal realizations using inactive units.
In a bias-free Gaussian model, a fixed planar teacher with three units has spurious minima at every student width of at least three \citep[Theorem~11]{zimmermann}.
Simply copying a neuron can also preserve stationarity \citep{fukumizu}.
None of these observations decides whether \emph{every} number of distinct active directions can arise by local attraction for one fixed regression problem.
In fact, copying with an unfortunate choice of signs produces a saddle in our example.

\paragraph{What we hold fixed.}
We choose the input law, a strongly convex polynomial target and a positive excess-risk margin once.
For every $k$ we then choose one predictor $N_k$ with $k$ nonparallel break planes.
Only now do we specify the network width $m\ge k$ and how many units should converge to each plane.
The entire allocation can be prescribed, even when the initial directions must be distinct.
In particular, taking $m=k$ gives arbitrarily many directions without duplicating a unit.

The mechanism connects a local calculation to a global construction.
For a single plane the key quantity is the residual integrated against squared displacements of that plane.
We show how to choose the signs of the copies and how to exclude escape through a vanished unit.
The difficult part is to maintain the required curvature on arbitrarily many increasingly close planes with the \emph{same} polynomial.
A final comparison reveals which width governs conditioning.
Among all allowed rescalings of the constructed splits, the best condition number on the positive Hessian spectrum is of order $k^4$, even as $m$ grows at fixed $k$.

\section{The Same Target at Every Width}
\outlineat{1}{\thesection. The Same Target at Every Width}
\label{sec:regression}
Let $X$ be uniform on $\mathcal D=[0,1]\times[-1,1]^2$.
We minimize population squared error over all $5m$ parameters of a shallow network with signed scalar output weights, trainable input biases and no output bias or affine skip.
Write $s_+=\max(s,0)$ and set
\[
  N_\theta(X)=\sum_{i=1}^m a_i(w_i^\top X+b_i)_+,\qquad
  q_i=(w_i,b_i).
\]
For a target $f$, write $E(N)=\tfrac12\mathbb E[(N(X)-f(X))^2]$ and $\mathcal L(\theta)=E(N_\theta)$.
In the original Euclidean parameters the dynamics are
\[
 \dot\theta=-\nabla\mathcal L(\theta),\qquad
 \theta^+=\theta-\eta\nabla\mathcal L(\theta).
\]
All trajectories in our attraction result stay in a region where $\mathcal L$ is $C^2$.
We write $\mathcal N_m$ for functions representable with at most $m$ units and use $\langle\cdot,\cdot\rangle$ and $\norm{\cdot}_2$ for the population inner product and norm.

A \emph{break plane} is a zero set of $w_i^\top X+b_i$ with $w_i\ne0$.
It is \emph{effective} if it cuts the interior of $\mathcal D$ and the predictor's gradient jumps across it.
The effective width counts distinct effective planes.
Copies on one plane with the same active side form a group.
We measure direction differences on unit normals by $\min(\norm{v-w},\norm{v+w})$.
For example, $a(l)_+$ and $-a(l)_+$ with identical affine form $l$ give two active units on a plane cutting the interior, yet their sum has no gradient jump.
Our limits exclude such cancellation on every plane.

\subsection{Which Limits Can Training Reach?}
\outlineat{2}{\thesubsection. Which Limits Can Training Reach?}
Number the planes of $N_k$ once, independently of $m$.
An allocation $(m_1,\ldots,m_k)$ specifies a positive integer number of units on each of these geometric planes, with $\sum_jm_j=m$.

\begin{theorem}[Attraction at prescribed widths]
\label{thm:attraction}
There are a polynomial $f$ strongly convex on a neighborhood of $\mathcal D$, constants $\delta,\eta_0>0$, and functions $N_k\in\mathcal N_k$ for every $k\ge1$ with the following properties.

For every $m\ge k$ and every allocation, there is a nonempty open set in $\mathbb R^{5m}$ of initial parameters with pairwise distinct directions.
From this set, gradient flow converges exponentially to local minima realizing $N_k$ with that allocation.
Full-batch gradient descent converges geometrically to such minima from the same set for every constant step $0<\eta\le\eta_0$.

All limiting normals and output weights are nonzero.
Each of the $k$ groups has one positive output weight and all remaining weights negative.
The $k$ effective planes have pairwise distinct directions, with minimum separation of order $1/k$ for $k\ge2$.
The minimum width representing $N_k$ is $k$, even allowing an affine term, and
\[
 E(N_k)\ \ge\ \inf_{N\in\mathcal N_m} E(N)+\delta .
\]
\end{theorem}

Two quantifiers are important here.
First, after fixing $k$, every allocation at every larger width gives exactly the same function $N_k$.
A width-$100$ network can converge to the same two-plane predictor as a width-$3$ network, with all $100$ units active.
Second, both the risk gap and the admissible step threshold are uniform.
The open set and the convergence rate can depend on the allocation.
The claim concerns existence of such sets and leaves their probability under a given initialization law open.

\subsection{How Many Minima Realize One Predictor?}
\outlineat{2}{\thesubsection. How Many Minima Realize One Predictor?}
\label{sec:components-statement}
Write $\mathcal M_m$ for the set of all local minima in $\mathbb R^{5m}$ with its subspace topology.
Permuting the units changes their labels while leaving the geometric planes fixed.
We first factor out this symmetry by taking the quotient by $S_m$.

\begin{theorem}[Components at fixed output]
\label{thm:components}
For the same choice in Theorem~\ref{thm:attraction}, at least $\binom{m-1}{k-1}$ connected components of $\mathcal M_m/S_m$ consist entirely of realizations of $N_k$.
Each indicated component is homeomorphic to $\mathbb R^{2m-k}$ and attracts an open set under gradient flow.
With unit labels retained, the lower bound for $N_k$ is $m!k^{m-k}/(m-k)!$.

In total, $\mathcal M_m/S_m$ has at least $2^{m-1}$ connected components.
For fixed $k$, the indicated components share a point in their closures in the ambient quotient.
Paths of stationary parameters join them at constant output and loss.
For $m>k$ the common point fails to be a local minimum.
\end{theorem}

To see why we count \emph{ordered} allocations, take the two-plane predictor in Figure~\ref{fig:split-path}.
Permuting the labels of its three units preserves the number of copies on $P$.
It cannot turn $(2,1)$ into $(1,2)$.
The proof must additionally exclude continuous changes of the planes themselves, including paths that pass through a different function.

At width ten the bound gives $512$ components, of which $126$ already arise from $N_5$.
The lower bound on the count survives after also identifying independent positive rescalings of units (Corollary~\ref{cor:quotient}).
The homeomorphism above concerns the permutation quotient only.
The component count has no implication of an equally large number of different predictors or of a positive loss barrier.

\section{Why Coincident Units Can Attract}
\outlineat{1}{\thesection. Why Coincident Units Can Attract}
\label{sec:mechanism}
Splitting a neuron preserves the predictor at the instant of duplication.
To see what training does next, we must perturb the copies independently.
This separates motions of the whole group from changes in the relative positions of its planes.

\subsection{A Two-Copy Test}
\outlineat{2}{\thesubsection. A Two-Copy Test}
Fix a stationary representation of $N_k$ by $k$ positive units, called the \emph{parent}.
Normalize each affine form by fixing one nonzero input coefficient to $+1$ or $-1$, absorbing its magnitude into the output weight.
A unit has the form $A(l_T)_+$, where $A>0$ and $T$ contains the three remaining affine coefficients.
There are $4k$ effective coordinates and $k$ redundant scales.
We seek a parent with positive curvature whenever these effective coordinates change.
This condition can coexist with negative curvature in the part of the Hessian that measures motion of a single plane.

Let $r=N_k-f$.
Translating or tilting a plane changes the region where its unit is active.
In the loss Hessian this contributes the second derivative of $\varphi_r(T)=\langle r,(l_T)_+\rangle$, with the residual held fixed.
In coordinates rescaled to the unit cube this derivative is the \emph{face form}
\[
 D^2\varphi_r(T)[v,v]=
 \int_{\{l_T=0\}\cap[0,1]^3}
 \frac{r\,(\partial_v l_T)^2}{|\nabla l_T|}\,d\mathcal H^2.
\]
Integration first in the normalized coordinate gives the formula by differentiating the endpoint of the active interval.
This also explains how the population loss can be twice continuously differentiable even at coincident planes (Appendix~\ref{sec:moving-plane}).

The distinction is visible in the parent second variation.
For variations of the amplitudes and positions, let $\delta N$ be the first variation of the predictor.
At stationarity, mixed amplitude-position terms paired with $r$ vanish.
The second variation of the loss is
\[
 \norm{\delta N}_2^2+
 \sum_{j=1}^k A_j D^2\varphi_r(T_j)[\delta T_j,\delta T_j].
\]
We require this sum to be positive for every nonzero effective variation while every face form is negative definite.
At the parent the volume term dominates.
Splitting creates directions in which that entire term disappears.

Write $P(v)=-D^2\varphi_r(T)[v,v]$.
Split one unit into copies with nonzero signed amplitudes $B_i$ summing to $A$.
Consider displacements $v_i$ with $\sum_i B_i v_i=0$.
Their first-order change in output vanishes, so the entire second variation in these directions is
\begin{equation}
 \label{eq:relative-main}
 -\sum_i B_i P(v_i).
\end{equation}

For two equal positive copies, take $v_1=-v_2=v$.
Equation~\eqref{eq:relative-main} gives $-AP(v)<0$ for $v\ne0$.
Now give the copies amplitudes $A+t$ and $-t$, with $t>0$.
The constraint requires $v_1=t v_2/(A+t)$, giving
\[
 -(A+t)P(v_1)+tP(v_2)=\frac{At}{A+t}P(v_2).
\]
This is positive for every nonzero relative motion.
The same predictor at the same loss has changed from a saddle to a configuration that resists separation.

\subsection{From Curvature to Convergence}
\outlineat{2}{\thesubsection. From Curvature to Convergence}
For an arbitrary group the weighted mean displacement moves the parent plane.
Subtracting that mean leaves exactly the constraint in \eqref{eq:relative-main}.
In each of the three coordinates the constraint removes one positive direction of the diagonal form with entries $B_i$, since the sum of the entries is $A>0$.
After negation, each positive copy beyond the first contributes three unstable directions.
If $p$ copies in total are positive, the positive, negative and zero eigenvalue counts are
\[
  \bigl(4k+3(m-p),\;3(p-k),\;2m-k\bigr).
\]
Proposition~\ref{thm:split-inertia} proves this count in the original parameters.

When $p=k$, the entire kernel is accounted for by the $m$ unit rescalings and $m-k$ ways to redistribute amplitudes within groups.
These directions are tangent to a smooth family of constant-output stationary points.
The Hessian is positive definite transverse to that family.
For a nearby parameter $\theta$, let $d$ be the distance to the family in a local tube.
Taylor expansion gives $\frac{d}{dt}(d^2)\le-2a d^2$ along the flow and speed at most $Bd$ for local constants $a,B>0$.
The remaining trajectory has length at most $Bd/a$.
Starting sufficiently close therefore ensures convergence to a single point even though the minimizer is nonisolated.
The same distance estimate gives local contraction for small discrete steps (Appendix~\ref{sec:convergence}).
We return to the uniform choice of step in Section~\ref{sec:conditioning-statement}.

\subsection{Why the Components Stay Separate}
\outlineat{2}{\thesubsection. Why the Components Stay Separate}
Fix the assignment of labeled units to planes and signs.
The negative magnitudes and all scales vary freely over positive values.
The positive amplitude on each plane is determined by the others.
This gives a connected family $\mathcal F$.
Normal curvature makes it locally exhaustive among stationary points by the implicit function theorem, hence relatively open in $\mathcal M_m$.

The global issue is whether $\mathcal F$ can end at another minimum.
At any finite boundary point outside $\mathcal F$, at least one negative copy disappears.
Its incoming form $q$, output weight $a$, or both must vanish.
Restoring that unit with output $u$ changes the risk by exactly
\[
 \langle r,u\rangle+\tfrac12\norm{u}_2^2.
\]
If only $a$ vanishes, perturb its plane slightly.
Stationarity and negative face curvature imply $\varphi_r(T')<0$ at a nearby distinct plane.
A sufficiently small positive output weight then lowers the loss.

If $q$ vanishes, the disappearing unit has lost its direction.
Here the construction supplies one extra condition, shared by every parent.
On the rescaled cube let $\psi=(y_1+y_2-19/10)_+$.
We arrange $\langle f,\psi\rangle<0$.
Since $N_k\ge0$, we have $\langle r,\psi\rangle>0$.
An incoming form proportional to that of $\psi$ with negative output weight gives descent.
When both factors vanish, choosing both of order $\sqrt\epsilon$ realizes $u=-\epsilon\psi$ arbitrarily close to the zero pair.
For the two-plane parent in Figure~\ref{fig:split-path}, $\norm{\psi}_2^2=1/120000$, so the descent arrow has a quantitative interpretation,
\[
 \Delta\mathcal L=-\epsilon\langle N_2-f,\psi\rangle+
             \epsilon^2/240000<0
\]
for sufficiently small $\epsilon>0$.
The decrease is quadratic in the size of the parameter perturbation, consistent with stationarity of the zero pair.

These tests make $\mathcal F$ relatively closed as well as open in the full set of minima.
They exclude detours through other predictors too.
After taking permutations, what remains of a label assignment is precisely its ordered allocation.
Placing $k-1$ separators in $m-1$ gaps gives the binomial count in Theorem~\ref{thm:components}.

To obtain the connecting path, balance the two factors of every unit, shrink all negative amplitudes to zero and adjust each positive amplitude to keep the group sum fixed.
The resulting parent with $m-k$ zero pairs is stationary because a perturbation of a zero pair changes its output only to second order.
Reversing the construction reaches any other allocation.
Appendix~\ref{sec:components} proves the topology and the corresponding results with scales removed or imbalances fixed.

\section{How One Polynomial Supports Every Width}
\outlineat{1}{\thesection. How One Polynomial Supports Every Width}
\label{sec:construction}
The splitting argument reduces the problem to building parents.
For every $k$ we need $k$ positive hinges with a positive definite effective Hessian, strictly negative face forms and a common risk gap.
One might construct a good fit separately for each $k$ and approximate each target by a polynomial.
This would allow the approximation tolerance, and thus the target, to depend on $k$.
The smallest parent eigenvalue actually tends to zero.
The construction below controls precisely the integrals appearing in the loss derivatives so that a single polynomial suffices.

\subsection{Two Ways to Place the Planes}
\begin{figure}[t]
 \centering
 \begin{tikzpicture}[x=.315\linewidth,y=.30\linewidth,font=\footnotesize]
 \definecolor{frame}{HTML}{879CAE}
 \node[anchor=west,font=\footnotesize\bfseries] at (-.13,1.16) {(a) Transverse hinges};
 \fill[deep!10] (0,0)--(.8,0)--(8/25,9/50)--(.1,.4)--(0,.8)--cycle;
 \foreach \x/\y/\u/\v in {0/1/.09/.91,1/1/.91/.91,1/0/.92/.09}
    \fill[warm!26] (\x,\y)--(\u,\y)--(\x,\v)--cycle;
 \draw[frame] (0,0) rectangle (1,1);
 \foreach \a/\b in {.2/.8,.5/.5,.8/.3}
    \draw[deep,thick] (\a,0)--(0,\b);
 \node[left] at (0,.52) {$y_2$};
 \node[below] at (.5,-.015) {$y_1$};
 \node[warm,align=center] at (.61,.70) {corner\\units};
 \draw[->,warm,thin] (.81,.80)--(.94,.95);
 \node[anchor=west,font=\footnotesize\bfseries] at (1.43,1.16) {(b) Reference fan};
 \begin{scope}[shift={(1.54,0)}]
   \fill[cool!7] (.18,0)--(.115,1)--(1,1)--(1,0)--cycle;
   \draw[frame] (0,0) rectangle (1,1);
   \draw[dashed,frame] (.18,0)--(.115,1);
   \foreach \j in {1,...,5}{
     \pgfmathsetmacro{\t}{(\j-1+1/sqrt(6))/(5+1/sqrt(6))}
     \draw[cool,thick] ({.18+.82*\t},0)--({.115+.885*\t},1);
   }
   \node[below] at (.68,-.015) {$x$};
   \node[below] at (.18,-.015) {$b(0)$};
   \node[below] at (1,-.015) {$1$};
   \node[left] at (0,.52) {$y_1$};
 \end{scope}
\end{tikzpicture}
 \caption{\textbf{Two ways of placing the hinges.}
    (a) The shaded region near the origin is the union of the three unperturbed transverse triangles.
    The other three corners show enlarged schematic supports for $k\le3$ at $\lambda=0$. Perturbation may tilt the planes.
    (b) A magnified strip ending at $x=1$. The dashed line marks its left edge $b(y_1)$. Five blue graphs show the reference positions
    for $k=8$. Each is active to its right. The change in strip length makes their slopes distinct.}
 \label{fig:parent-geometry}
\end{figure}
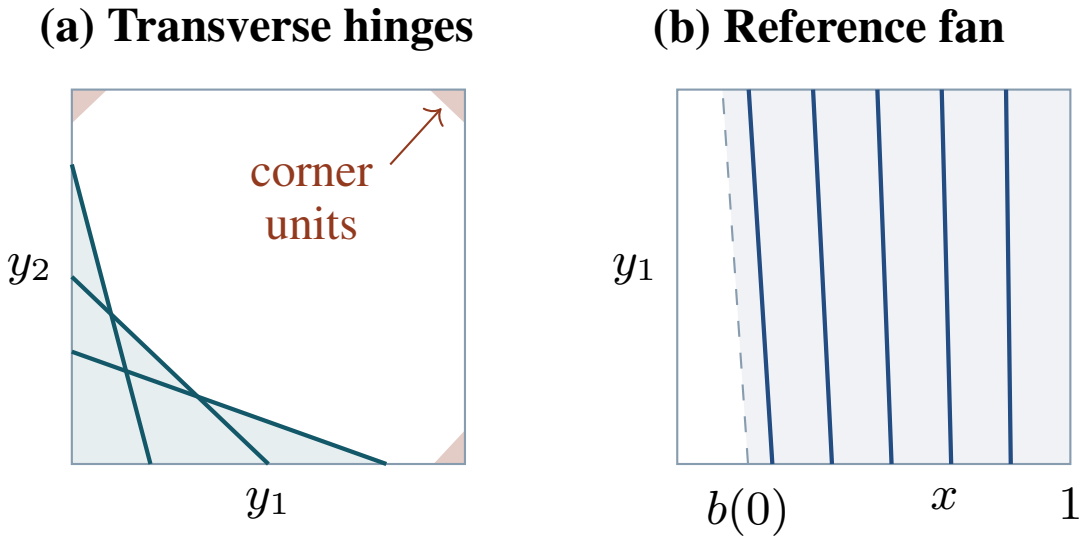

\outlineat{2}{\thesubsection. Two Ways to Place the Planes}
Write the rescaled input as $(x,y)\in[0,1]\times Y$ with $Y=[0,1]^2$.
Start with three hinges on $Y$,
\[
 G(y)=\sum_{i=1}^3(l_i(y))_+,\qquad
 l_i(y)=1-y_1/a_i-y_2/b_i .
\]
We choose the three pairs of intercepts as $(1/5,4/5)$, $(1/2,1/2)$ and $(4/5,3/10)$.
Their active triangles overlap near the origin.
This leaves three corners free for small, disjoint active regions (Figure~\ref{fig:parent-geometry}a).

The free corners supply the parents at $k=1,2,3$.
We construct a strongly convex polynomial $g(y)$ close to $G$ with one small positive hinge fitted at each free corner.
Any nonempty subset of the three gives a strict minimum in effective coordinates.
For $k\ge4$ we instead use the three original transverse hinges, perturbed slightly, and place $n=k-3$ additional planes in a thin strip near $x=1$.
We call this ordered collection of planes the \emph{fan}.

The same $g$ must work in both regimes.
On the original break segments we impose $g>G$ to make the residual strictly negative there.
Away from the segments we correct fifteen moments of $G-g$.
Six test all quadratic polynomials in $y$ and nine test affine functions on the three active triangles.
These equalities keep the smoothing from introducing a first-order error in the relevant directions.
The correction uses five cells on which the active set is fixed.
An invertible moment matrix lets us restore the equalities while preserving the strict inequalities.
Proposition~\ref{thm:transverse-moments} constructs $g$ and Lemma~\ref{thm:corner-test} verifies the sign of the corner test used for component separation.

\subsection{Matching What a Moving Plane Measures}
\outlineat{2}{\thesubsection. Matching What a Moving Plane Measures}
A one-dimensional quadratic has a useful property.
On $[a,a+w]$ the best affine fit $B$ to $u^2$ has residual
\[
 B(u)-u^2=(u-a)(a+w-u)-w^2/6 .
\]
The residual is orthogonal to affine functions and negative at both ends.
Equal-length intervals therefore give a continuous piecewise affine fit with the desired residual sign at each knot.
We use the stationary mesh of \citet[Appendix~A.5]{yarotsky} on each slice.

Using the same knots on every slice would give parallel planes.
Instead let the strip length vary with $y_1$,
\[
 L=\ell(1+\beta y_1),\quad b=1-L,\quad u=(x-b)/L,
\]
where $\ell,\beta>0$ are small and fixed.
In the variable $u$, put $c=1/\sqrt6$, $h=1/(n+c)$ and $t_j=(j-1+c)h$ for $1\le j\le n+1$.
The first fit starts at zero at $t_1$, and $t_{n+1}=1$.
The first $n$ knots give affine graphs $T_j=b+Lt_j$ whose successive slopes differ by $\ell\beta h$.
In particular the fan changes direction as well as position (Figure~\ref{fig:parent-geometry}b).

We would like the fan to fit $W=(x-b)_+^2/L$.
This target is only piecewise smooth and contains a reciprocal of the strip length.
What matters for a graph inside the strip is its pairing with a hinge.
Let $F=(x-b)^2/L$ be the full quadratic.
For each affine $T$ taking values in $(0,1)$ we impose
\begin{equation}
  \label{eq:main-moment}
  \langle (x-T)_+,f-G-\lambda F\rangle=0 .
\end{equation}
Differentiating twice in $T$ also matches the face integrals.
For a transverse plane, which sees both sides of $b$, its variations take the form $H_i=\ind_{\{l_i>0\}}q$ with $q$ affine in $(x,y)$.
We impose $\langle H_i,f-G-\lambda W\rangle=0$.
The two identities serve different purposes.
In the fan, the full quadratic lets us differentiate in the graph position.
For the transverse units, truncation retains the interval where all fan hinges are inactive.

Although \eqref{eq:main-moment} ranges over infinitely many graphs, integration in $x$ reduces it to finitely many conditions.
Integrating $(x-T)$ against $1$, $x-\tfrac12$ and $(x-b)^2$ from $T$ to $1$ gives polynomials in $y$ of degrees at most $2,3,4$.
This suggests projecting $1/L$ onto the degree-four polynomials to obtain $p$, and taking
\[
 \begin{aligned}
 f(x,y)=g(y)+\lambda\bigl(& (x-b)^2p(y)+p_0(y)\\
                          & +(x-\tfrac12)p_1(y)\bigr).
 \end{aligned}
\]
The two corrections are orthogonal to polynomials through degrees two and three, respectively, leaving enough freedom to match the transverse moments.
Their degrees are at most four and five.
Thus the perturbation has degree at most six, with no such bound asserted for $g$.
For small fixed $\beta$ the projection $p$ is positive, and for sufficiently small $\lambda>0$ the polynomial $f$ is strongly convex on a neighborhood of the box (Appendix~\ref{sec:target}).

\subsection{Why the Reference Fan Must Move}
\outlineat{2}{\thesubsection. Why the Reference Fan Must Move}
The moment identities alone do not give a stationary network.
Let $S_0$ be the continuous fit to $W$ obtained above, zero before the first knot, and set $N_0=G+\lambda S_0$.
The residual has zero mean on each fitted interval.
On $0<u<t_1$, however, the fit is zero and $W=Lu^2$.
The derivative for a constant shift of transverse hinge $i$ is therefore
\[
 \langle N_0-f,\ind_{\{l_i>0\}}\rangle
   =-\frac{\lambda t_1^3}{3}\int_{\{l_i>0\}}L^2\,dy<0 .
\]
This term remains even with exact polynomial moments.
Freezing the transverse planes would miss a descent direction.

We minimize over a compact box in which the transverse forms can move, fan positions vary by at most $\tau\ell h$, and amplitudes vary by at most $h/4$ from the reference values before multiplication by $\lambda$.
Choose $0<\tau<\min(\beta/10,1/100)$.
The displacement allowance preserves the order of the graphs and keeps their slopes distinct.

Why can we control the shift uniformly as more knots are added?
On $x<1/2$ every fan unit is inactive, so an error in the transverse parameters is exposed on a slab of fixed volume.
Its squared contribution controls the size of the displacement.
The derivative left by the initial interval is only of order $\lambda\ell^2 h^3$.
Completing the square against the slab contribution leaves an error of order $\lambda^2\ell^4 h^6$ in the loss bound.

Write $d_Y$ for the Euclidean size of the transverse coefficient perturbation and $e_j$ for the shift of knot $j$ in the $u$ coordinate, with $e_{n+1}=0$.
Every point in the box with loss at most $E(N_0)$ satisfies
\[
 d_Y\le C\lambda\ell^2h^3,\qquad
 \sum_{j=1}^n\norm{e_{j+1}-e_j}_2^2\le C\ell h^3 .
\]
The first estimate makes the transverse error small even compared with the shrinking mesh.
The second controls accumulated shifts by summing from the fixed right endpoint.
Together with a bound on the deviation from each affine fit, these estimates put the minimizer strictly inside the box and preserve the negative face forms (Lemma~\ref{thm:loss-bound} and Proposition~\ref{thm:interior}).

\subsection{Strict Curvature as the Mesh Shrinks}
\outlineat{2}{\thesubsection. Strict Curvature as the Mesh Shrinks}
At the interior minimum the Hessian is semidefinite.
Strict positivity is delicate because the negative face term that stabilizes a split nearly cancels the volume term for slowly varying slopes.

Let $S'$ be the perturbed fan before scaling by $\lambda$.
On interval $j$ with midpoint $U_j$, write
\[
 \delta S'/L=\pi_j(y)+(\xi_j/h)(u-U_j).
\]
Tilting a plane can change the mean $\pi_j(y)$.
The slope $\xi_j/h=\sum_{i\le j}\delta A'_i$ is independent of $y$.
Write $[v]=\int_Y(1+\beta y_1)^3 v(y)\,dy$ and set
\[
 \begin{aligned}
 D&=\xi_1^2+\xi_n^2+\sum_{j=2}^n(\xi_j-\xi_{j-1})^2,\\
 \mathcal A&=\sum_j[\pi_j^2]+D .
 \end{aligned}
\]
The reference form controls $\mathcal A$.
Summing differences from the first endpoint gives $\max_j\xi_j^2\lesssim D/h$ since $n<1/h$.
Bounding $\sum_j\xi_j^2$ directly would cost another factor $1/h$.

Consider the perturbed interval width $ha_j=h(1+s_j)$ and let $\mu_j$ be the mean fitting error including the linear transverse correction, divided by $h^2$ ($m_j$ in Appendix~\ref{sec:curvature}).
For graph positions $T'_j$ and amplitudes $A'_j$, set $\delta T'_j=-L/A'_j$ and, if $j<n$, $\delta T'_{j+1}=L/A'_{j+1}$, with all other parameters fixed.
Then $\delta S'/L$ is the interval indicator.
Stationarity gives $|[a_j\mu_j]|\lesssim\lambda\ell^3h^4$ by \eqref{eq:signed-mean}.
Since $[\mu_j]=[a_j\mu_j]-[s_j\mu_j]$ and $\sum_j[s_j^2+\mu_j^2]\lesssim\ell h$ by \eqref{eq:error-budget}, twice the mean term in \eqref{eq:linear-terms} satisfies
\[
 \begin{aligned}
 \left|\sum_{j=2}^n[\bar\mu_j]\bar\xi_j^2\right|
 &\le \max_j\xi_j^2\sum_j|[\mu_j]|\\
 &\lesssim (D/h)(\ell h+\lambda\ell^3h^3)
 \lesssim \ell D .
 \end{aligned}
\]
Bars average adjacent values. The independence of $\xi_j$ from $y$ lets us integrate the signed errors before taking absolute values.

In Appendix~\ref{sec:curvature} the leading width terms cancel and summation by parts controls the remaining slope differences.
The normalized fan form is at least $(1/100-C\sqrt\ell)\mathcal A$.
One small $\ell$ works for every $n$ and also lets the transverse curvature absorb the mixed terms.
In absorbed coordinates the smallest eigenvalue is then of order $k^{-3}$ for the fixed target (Corollary~\ref{thm:eigenvalue}).

\subsection{A Risk Gap That Survives Widening}
\outlineat{2}{\thesubsection. A Risk Gap That Survives Widening}
The two parent geometries also provide competitors for one another.
For $k\le3$, the small corner fits are close to zero whereas the target is close to $G$.
Using just the first transverse hinge improves on zero by at least half that hinge's squared norm for target $G$.
For $k\ge4$, the parents are uniformly close to $G$.
At $\lambda=0$, add one fitted corner hinge $U_v$ to $G$.
Its support is disjoint from that of $G$, and amplitude stationarity gives $\langle g,U_v\rangle=\norm{U_v}_2^2$.
This four-unit competitor improves the risk by $\norm{U_v}_2^2/2$.

Both improvements retain a positive margin after fixing the approximation accuracy and taking $\lambda$ small once.
Each competitor fits within every width where it is used.
Appendix~\ref{sec:risk-gap} records the order of choices and completes the construction.
Finally, any exact representation must cover an open patch of each gradient jump by one of its own planes.
An affine term cannot supply such a jump.
This proves the claimed minimum representation width.

\section{What Rescaling Can Achieve}
\outlineat{1}{\thesection. What Rescaling Can Achieve}
\label{sec:conditioning-statement}
Changing a unit's scale leaves its function unchanged and can substantially change the Hessian \citep{dinh}.
Could favorable scales remove the poor conditioning caused by the closely spaced planes?
We ask this question in the original $5m$ parameters after removing the zero eigenvalues associated with continuous symmetries.

\begin{theorem}[Optimal conditioning of the splits]
\label{thm:conditioning}
Fix the selected positive parents of $N_k$.
Consider any splitting into copies with the same active side in each group, one positive output per group and all other outputs negative.
At every positive rescaling, the original loss Hessian $H$ satisfies
\[
 \kappa_+(H)=\frac{\lambda_{\max}(H)}{\lambda_{\min}^+(H)}
    \ge c_f k^4 ,
\]
where $\lambda_{\min}^+$ is the smallest strictly positive eigenvalue.
Every allocation admits representatives with
\[
 \lambda_{\max}(H)\asymp_f 1,\qquad
 \lambda_{\min}^+(H)\asymp_f k^{-4}.
\]
The constants are independent of $m,k$ and the allocation.
\end{theorem}

\paragraph{Why a fourth power remains.}
Write the absorbed parent units as $(V_j)_+$, let $E_j$ be the unit coefficient vector in the direction of $V_j$, and denote the input forms of its copies by $U_{ji}$.
Set $S_j=\sum_i(a_{ji}^2+|U_{ji}|^2)$, using the Euclidean coefficient norm.
There is a variation $g_j$ orthogonal to the kernel with squared norm $S_j$ and output derivative $S_j(E_j)_+$.
It changes only the amplitude.
On these variations the Hessian is exactly the squared population norm of the output derivative.

Take a middle portion of the fan containing order $k$ consecutive planes and write $S$ for the sum of their $S_j$.
On a common region near $x=1$ all of their normalized hinges are bounded below.
Moving them together gives $\lambda_{\max}(H)\ge c_f S$.

Within that portion some five consecutive planes have total weight at most $CS/k$.
Five affine forms in three variables are linearly dependent.
Choose coefficients with $\sum_j c_j^2=1$ and $\sum_j c_j E_j=0$ on that block.
Then $v=\sum_j(c_j/S_j)g_j$ has squared norm at least $ck/S$.
Its output derivative vanishes outside a strip of width $O_f(k^{-1})$ and has height $O_f(k^{-1})$ inside.
Consequently
\[
  \lambda_{\min}^+(H)\le \frac{H[v,v]}{\norm{v}^2}
      \le C_f S k^{-4}.
\]
The same scale-dependent factor $S$ enters both tests and cancels in the ratio.
Appendix~\ref{sec:conditioning} gives the variations and handles the finitely many small widths.

\paragraph{Attaining the bound.}
Give a split group twice its parent amplitude in the positive copy and divide one parent amplitude equally among its negative copies in magnitude.
Singletons keep their original amplitude.
The total absolute share is then bounded independently of the number of copies.
Balancing the factors so that $|a_i|=\norm{q_i}$ gives the two orders in Theorem~\ref{thm:conditioning} (Remark~\ref{thm:balance}).
The proof bounds the norm of a representative modulo the kernel using both the parent Hessian and the face terms for relative motions.

To see the difference between a step threshold and a rate, let the normal spectrum on a small patch lie in $[\mu,L_*]$.
The upper endpoint can be fixed across all widths while $\mu$ can be chosen of order $k^{-4}$.
A step $0<\eta\le1/L_*$ contracts the linearized normal distance by at least the fraction $\eta\mu$.
Shrinking the tube makes the nonlinear remainder cost at most half this gain, so the distance contracts by a factor at most $1-\eta\mu/2$.
This completes the common-step assertion of Theorem~\ref{thm:attraction} (Appendix~\ref{par:tube}).
The argument allows the tube to shrink with $k$ and $m$.
The theorem optimizes over shares and scales of these signed splits.
Other representations of $N_k$ are outside its scope.

\section{Relation to Prior Work}
\outlineat{1}{\thesection. Relation to Prior Work}
\label{sec:related-work}
\paragraph{Spurious minima and effective directions.}
Suboptimal minima can involve dead units for one-dimensional affine targets \citep{cheridito} or arise from affine regions of activations \citep{christof}.
For orthogonal teachers, \citet{safran} certify spurious minima at widths six through twenty.
An extra unit can turn a nonglobal minimum into a saddle under further hypotheses \citep{safranWide}.
In the planar model of \citet[Proposition~12]{zimmermann}, critical points with positive student weights have at most twice the teacher width in distinct directions.
With our box distribution, biases and polynomial target, $m=k$ already gives unboundedly many directions with positive outputs.
Negative copies prescribe the additional multiplicities.

\paragraph{Embedding smaller networks.}
Splitting methods seek descent directions \citep{liuSplit,wuSigned}.
For smooth activations, \citet[Theorem~1(ii), Eq.~(13b)]{ding} identify the one-positive sign pattern under a negative definite inner Hessian.
For population ReLUs this curvature comes from a moving boundary.
We compute the full inertia and construct parents meeting the sign condition at every width.
The positive-mass splitting result of \citet[Lemma~31]{zimmermann} uses the opposite curvature sign.

\paragraph{Representation and connectivity.}
Minimality \citep{dereich}, identifiability \citep{stock} and hidden symmetries \citep{grigsby} concern representations of a predictor.
Connectivity can refer to sublevel sets \citep{nguyen} or permuted zero-loss solutions \citep{simsek}.
For empirical squared loss with analytic nonpolynomial activations, \citet[Proposition~5.2]{zhang} connect every point of their branch $\mathcal{C}^{r,0}$, with $r<m$ effective features, to a saddle by a line segment of stationary points preserving the predictor.
Could another route stay within the local minima?
In our ReLU model each split family is relatively open and closed in the full set of local minima (Appendix~\ref{sec:components}), giving at least $\binom{m-1}{k-1}$ components for fixed $k$ (Theorem~\ref{thm:components}).
No path of local minima can join distinct allocations even if the predictor varies.

\paragraph{Curvature and spacing.}
Fourth-power conditioning already occurs for a fixed uniform grid of ReLUs \citep[Appendix~A]{hong}.
Related bounds concern knot spacing \citep{cai} and Gram and stiffness matrices \citep[Theorem~4.3]{liuGeometry}.
Theorem~\ref{thm:conditioning} includes the residual curvature of moving planes and optimizes over all allowed scales and signed shares.

\section{Scope and Implications}
\outlineat{1}{\thesection. Scope and Implications}
\label{sec:limits}
\paragraph{What changes on a finite sample?}
If no sample lies on a break plane, small motions preserve the activation pattern.
At fixed amplitudes, every small relative shift satisfying $\sum_i B_i v_i=0$ in each group preserves every sample prediction exactly.
This gives $3(m-k)$ flat directions beyond scales and amplitude redistribution, consistent with empirical ReLU flatness under widening \citep{semiFlat}.
The same motions have strictly positive population curvature at the attracting splits.
Appendix~\ref{sec:finite} explains the extra stationarity assumption needed to identify an empirical Hessian kernel.

\paragraph{How likely is a given effective width?}
Analyses of gradient flow from small initialization study alignment and selection of simple predictors \citep{boursierFlow,boursierBias}.
Our open sets give a local existence result.
A conservation law for homogeneous networks \citep{du} illustrates how small their probability can be under additional assumptions.
Along smooth gradient flow the imbalance $a_i^2-\norm{q_i}^2$ is fixed.
If every initial imbalance is positive, no output can switch sign.
Reaching our width-$k$ splits requires exactly $k$ positive initial outputs.
Under almost-sure smooth flow and positive imbalances, independent fair initial signs thus give probability at most $2^{-m}\binom{m}{k}$ over all such allocations (Appendix~\ref{sec:signs}).
For instance, at $m=10$ and $k=5$, the $126$ allocations together require a sign event of probability $252/1024$.
Even on that event the signs alone do not imply convergence.
For fixed $k$ the upper bound tends to zero as $m$ grows.
It makes no prediction for general initialization laws or discrete descent.

\paragraph{Conclusion.}
For one strongly convex polynomial target, training can select any effective width from one to $m$ while all $m$ units remain active.
Even knowing the exact limiting predictor and the loss along a path between two realizations can leave their membership in the same component of minima undecided.
The missing information in the three-unit example is a direction of descent at the zero pair.
A question left open is how much probability a specified initialization law assigns to each family when signs are free to change.
\label{end:main}

\section*{Impact Statement}
\outlineat{1}{Impact Statement}
This paper studies local convergence in a constructed population regression problem.
Its immediate use is to clarify what can be inferred from the width of a network and from paths of constant loss.
The construction provides no estimate of failure rates in deployed systems.
Interpreting its open basins as frequencies under standard training could lead to unsupported claims about model reliability.

\section*{AI Disclosure Statement}
\outlineat{1}{AI Disclosure Statement}
Generative AI systems assisted with the mathematical arguments, proof drafts, literature review, manuscript preparation, figures, tables and verification code.
Checks included separate reviews of intermediate steps, comparisons across revisions, and checks of citations and cross-references.
The supplementary program recomputes the finite calculations in Appendices~\ref{sec:base-polynomial}, \ref{sec:interior-minimum} and~\ref{sec:curvature} using exact rational arithmetic.
These computational checks provide partial verification and do not by
themselves establish the general results. The final mathematical
arguments, proofs, citations, figures, tables, and verification code
were independently reviewed and verified by the authors, who take full
responsibility for the contents of the paper.
No generative AI system is part of the proposed construction or required
to reproduce it or run the verification code.

\phantomsection
\outlineat{1}{References}
\bibliographystyle{icml2027}
\bibliography{references/nn001}

\clearpage
\appendix
\onecolumn
\section{Why coincident planes attract}
\outlineat{1}{\thesection. Why coincident planes attract}
\label{sec:attraction}
Splitting a unit preserves the network output, so local stability depends on what happens when
the coincident copies move apart. Geometrically, shifting a break plane sweeps out a thin wedge
against the residual and contributes a surface integral---the \emph{face form}---to the second
variation. Assume the parent is stationary with positive definite Hessian in its effective
coordinates and all its face forms are negative definite. Two positive copies of a unit then
give a direction of negative curvature. With just one positive copy in each group and all
remaining copies negative, the relative motions instead add positive curvature and the split
manifold attracts nearby trajectories. We first derive this surface term in
Appendix~\ref{sec:moving-plane}, then establish the signed splitting inertia and a direct merging proof
of local minimality, and finally prove local convergence in the original parameters in
Appendix~\ref{sec:convergence}. The argument in this section applies to each parent constructed later.

\subsection{A surface integral for a moving plane}
\outlineat{2}{\thesubsection. A surface integral for a moving plane}
\label{sec:moving-plane}
For the construction we change coordinates to $(x,y)\in[0,1]\times[0,1]^2$ by mapping the last
two coordinates affinely onto the unit square. This preserves probability. The induced map on
affine coefficients is invertible and the map on projective directions is bi-Lipschitz. We use
these coordinates to check criticality and Hessian signs. The dynamical argument will use the
original Euclidean metric.

Near a nonzero input normal whose plane cuts the interior, divide the affine form by the
absolute value of one nonzero input coefficient and multiply the output weight by the same
factor. A unit now has the form $A(l_T)_+$, where one coefficient of $l_T$ is fixed to $+1$ or
$-1$ and $T$ consists of the other three affine coefficients. The four effective coordinates
$(A,T)$ together
with the positive scale form a smooth local chart. For $A>0$ one may instead absorb $A$ into the affine form.

Hold the continuous residual $r=N-f$ fixed and put $\varphi_r(T)=\langle r,(l_T)_+\rangle$. The second derivative along a vector $v$ is the quadratic form
\begin{equation}
  \label{eq:surface-integral}
 D^2\varphi_r(T)[v,v]=\int_{\{l_T=0\}\cap[0,1]^3}
 \frac{r\,(\partial_v l_T)^2}{|\nabla l_T|}\,d\mathcal H^2.
\end{equation}
We call this the \emph{face form}. It is negative definite precisely when the integral is
negative for every nonzero affine restriction to the plane. For $l_T=x-T(y)$ the surface
measure divided by the normal length becomes $dy$ on the base of the graph.

To see the formula, integrate first in the coordinate with fixed coefficient. The first
derivative uses the active half-space, and differentiation of its endpoint gives
\eqref{eq:surface-integral}. The exceptional base points where the endpoint lies exactly on a box face have
measure zero for planes cutting the interior. Bounded convergence gives continuity of the face
terms. In the loss Hessian the other terms come from products of first variations and from
differentiating the amplitude. They are continuous by the same volume argument. Thus the loss
is $C^2$ here, including at coincident planes. These statements also give continuous dependence
of its gradient and Hessian on the continuous target in the uniform norm.

\subsection{The splitting rule and its sign}
\outlineat{2}{\thesubsection. The splitting rule and its sign}
\label{sec:signed-split}
Assume for now that $N_k$ has a stationary representation by $k$ positive units on pairwise
nonparallel interior planes. We will use two hypotheses. The loss Hessian of the parent is
positive definite in the $4k$ effective coordinates, and the face form of $r=N_k-f$ is negative
definite on each plane. The first condition controls changes of the parent. The second controls
relative motions that leave the output unchanged to first order.

Write $q_i=(w_i,b_i)\in\mathbb R^4$ in the original coordinates. On each of the $k$ oriented
planes fix a normalized affine form $l_j$ in the chart of Appendix~\ref{sec:moving-plane}. In formulas
involving $q_i$ we identify $l_j$ with its coefficient vector after pulling it back to the
original box. Let $A_j>0$ be its amplitude in $N_k$. Represent the copies on this plane by
\[
 q_{ji}=s_{ji}l_j,\qquad s_{ji}>0,\qquad B_{ji}=s_{ji}a_{ji}\ne0,\qquad \sum_i B_{ji}=A_j.
\]
Let $p_j$ count positive copies in group $j$ and $p=\sum_j p_j$.

\begin{proposition}[Inertia of a signed split]
\label{thm:split-inertia}
All these splits are stationary. Their loss Hessians in the original parameters have positive, negative and zero eigenvalue counts
\[
 (4k+3(m-p),\quad 3(p-k),\quad 2m-k).
\]
In particular a group with two or more positive copies gives a strict saddle.
\end{proposition}

\begin{proof}
At coincidence, each amplitude derivative equals the corresponding parent derivative. The graph
derivatives are multiples of the parent graph derivatives. The loss is independent of the
scales, so every such split is stationary.

Suppress the group index and denote the parent amplitude by $A$. For a variation of the split parameters set
\[
 \delta A=\sum_i\delta B_i,\qquad \delta T=A^{-1}\sum_i B_i\delta T_i,\qquad v_i=\delta T_i-\delta T.
\]
The first variation of the output agrees with that of the parent under $(\delta
A,\delta T)$. In the second variation paired with $r$, all mixed amplitude and graph terms
vanish by parent stationarity. Write $P(v)=-D^2\varphi_r(T)[v,v]$. Since $\sum_i B_i v_i=0$,
subtracting the parent Hessian leaves, in this group, the form
\begin{equation}
  \label{eq:split-form}
 -\sum_i B_i P(\delta T_i)+A P(\delta T)=-\sum_i B_i P(v_i),\qquad \sum_i B_i v_i=0.
\end{equation}
The parent variables and these relative motions are independent coordinates on variations, together with the amplitude redistributions and scales.

Diagonalize $P$ in its three coordinates. In each coordinate the line of ones has positive
value $A_j$ on its generator for the diagonal form with entries $B_{ji}$. The constraint in
\eqref{eq:split-form} removes exactly that positive direction by taking its orthogonal complement for
this form. Negation leaves $m_j-p_j$ positive and $p_j-1$ negative directions per coordinate.
Add the $4k$ positive parent directions, the $m-k$ zero directions for redistributing
amplitudes and the $m$ zero directions for scaling units. The counts hold in the original
parameters because Hessians at stationary points transform by congruence.
\end{proof}

\paragraph{Two copies.}
For shares $B_1=A+t$ and $B_2=-t$ with $t>0$, $\sum_i B_i v_i=0$ gives $v_1=tv_2/(A+t)$. The
excess in \eqref{eq:split-form} is $AtP(v_2)/(A+t)>0$ for $v_2\ne0$. If both shares are $A/2$ and
$v_1=-v_2=v\ne0$, the same expression is $-AP(v)$. The two choices represent the same function,
with opposite curvature under a relative motion.

For the rest of this section require one positive output per group. Number it first, so that
$B_1=A+\sum_{i>1}|B_i|$. Weighted Cauchy--Schwarz applied to $B_1 v_1=\sum_{i>1}|B_i|v_i$ gives
\[
 -\sum_i B_iP(v_i)=\sum_{i>1}|B_i|P(v_i)-B_1 P(v_1)
 \ \ge\ \frac{A}{B_1}\sum_{i>1}|B_i|P(v_i).
\]
The split parameters with fixed assignment of labels and signs form a smooth manifold $\mathcal
M$ of dimension $2m-k$. Every member realizes $N_k$. The $m-k$ amplitude redistributions and
$m$ rescalings span the tangent space and exhaust the Hessian kernel. The Hessian is positive
definite in the normal directions.

\paragraph{A comparison by merging.}
There is also a direct proof of local minimality requiring only a parent minimum and strictly
negative face forms. For nearby copies recompute $A=\sum_i B_i>0$ using their current
amplitudes and merge each group at $T=\sum_i B_i T_i/A$. For a fixed split, the ratio $\sum_i
|B_i|/A$ is locally bounded. Hence, for the original position $T^*$, we have
$\norm{T-T^*}\le(\sum_i |B_i|/A)\max_i\norm{T_i-T^*}$ even with signed weights. With $r$ now
the residual of the entire merged network, $\varphi_r$ is strictly concave on a small convex
neighborhood of the original plane by continuity of \eqref{eq:surface-integral}. The identity
\[
 T_1=\frac{AT+\sum_{i>1}|B_i|T_i}{B_1}
\]
expresses $T_1$ as a convex combination of $T$ and the $T_i$ for $i>1$. Jensen's inequality
gives $\sum_i B_i\varphi_r(T_i)-A\varphi_r(T)\ge0$. Summing over groups and adding half the
squared norm of the total output difference shows that the nearby split has loss at least that
of its merge, which in turn has loss at least that of the parent. This is the signed version of
the positive-mass comparison in \citet[Lemma~31]{zimmermann}. The Hessian calculation above provides
the additional curvature needed for attraction.

\subsection{Convergence in the original parameters}
\outlineat{2}{\thesubsection. Convergence in the original parameters}
\label{sec:convergence}
Take a compact patch of $\mathcal M$ inside a slightly larger smooth patch. In a sufficiently
small tube, let $\pi\theta$ be the nearest point on the extended patch and set
$d=\norm{\theta-\pi\theta}$ in the original parameters. The vector $\theta-\pi\theta$ is
normal. Taylor expansion along this vector gives local minimality. Applying the same argument
to the gradient and using compactness gives constants $a,B>0$ such that
\[
 \langle\theta-\pi\theta,\nabla\mathcal L(\theta)\rangle\ge ad^2,\qquad
 \norm{\nabla\mathcal L(\theta)}\le Bd.
\]
Along the flow, the velocity of the projected point is tangent to $\mathcal M$, so
$(d^2)'=-2\langle\theta-\pi\theta,\nabla\mathcal L(\theta)\rangle\le-2ad^2$. Consequently the
remaining path length is bounded by $Bd/a$. For descent with step $\eta>0$, comparison with the
current projected point gives
\[
 d_{\mathrm{next}}^2\le(1-2a\eta+B^2\eta^2)d^2.
\]
For $0<\eta\le a/B^2$ the distance contracts by a factor at most $1-a\eta/2$. Summing the step
lengths gives total displacement at most $2Bd_{\mathrm{initial}}/a$. In either dynamics, start
over a smaller patch so close that this bound is less than the distance to the edge of the
tube. This precludes a first exit. The tail length tends to zero at the corresponding
exponential or geometric rate, so the parameters converge to a single point of $\mathcal M$.

The conditions that a pair of initial directions be parallel define closed sets with empty
interior here. Removing their finite union still leaves a nonempty open set. The step bound
$a/B^2$ above is local. Appendix~\ref{sec:conditioning} uses more precise spectral information to obtain a
common threshold at selected representatives.

\section{Why different multiplicities give different components}
\outlineat{1}{\thesection. Why different multiplicities give different components}
\label{sec:components}
The local calculation leaves a global question: could a negative copy shrink to zero on one
plane and reappear on another, joining two of the attracting families inside $\mathcal M_m$? To
rule this out, we first show that each labeled split family is relatively open in $\mathcal
M_m$, and then prove that every finite boundary limit where a negative copy disappears admits
arbitrarily close points of strictly lower loss. From this we deduce the component counts with
and without unit labels, identify the quotient topology and constant-loss stationary paths, and
verify persistence on invariant imbalance slices.

We continue to assume the two parent properties of Appendix~\ref{sec:attraction}. Negative face curvature
alone excludes boundary limits where a disappearing copy's output weight vanishes, but when its
incoming affine form vanishes while its negative output weight stays nonzero the plane geometry
is lost. To handle that case uniformly across all $k$, we use a single test function on the
unit square $Y=[0,1]^2$, extended constantly in $x$,
\begin{equation}
  \label{eq:corner-witness}
 \psi(y)=(y_1+y_2-19/10)_+,\qquad I=\int_Y\psi\,dy=1/6000,\qquad \langle f,\psi\rangle<0.
\end{equation}
The integral follows by integrating over the triangle $2-y_1-y_2<1/10$. Lemma~\ref{thm:corner-test}
will ensure the strict sign for the very same target used to construct all the parents. As
$N_k\ge0$, the residual $R=N_k-f$ satisfies $\langle R,\psi\rangle\ge-\langle f,\psi\rangle>0$
uniformly in $k$. The affine change in Appendix~\ref{sec:moving-plane} makes $\psi$ a single ReLU in the
original coordinates as well.

\subsection{Relative openness and the three possible boundary limits}
\outlineat{2}{\thesubsection. Relative openness and the three possible boundary limits}
\label{sec:boundary}
Fix $k$ and assign each unit label to one of the $k$ planes, designating exactly one positive
unit per plane. Let $\mathcal F$ be the family of all splits with this assignment and these
signs. The $m-k$ negative magnitudes $|B_{ji}|$ are free positive variables. The positive
amplitude in a group is $A_j$ plus their sum in that group. All $m$ scales are free and
positive. Thus $\mathcal F$ is a connected smooth manifold of dimension $2m-k$. The tube
argument of Appendix~\ref{sec:convergence} gives local minimality.

By Proposition~\ref{thm:split-inertia} its tangent space is precisely the Hessian kernel. In coordinates
flattening $\mathcal F$, the equation for the normal gradient has invertible normal derivative.
The implicit function theorem therefore makes the family locally exhaustive among stationary
points. This proves relative openness in $\mathcal M_m$.

Consider any convergent sequence from $\mathcal F$. The amplitudes stay bounded and the
positive copy of each group retains amplitude at least $A_j$. Any boundary point outside
$\mathcal F$ must lose a negative copy. The residual there is still $R=N_k-f$. Fix the other
units. For any inserted output $u$ of the lost copy the change in loss is
\[
 \langle R,u\rangle+\tfrac12\norm{u}_2^2.
\]
There are three possibilities for that copy.
\begin{enumerate}
\item \emph{The incoming affine form vanishes and $a<0$.} Keep $a$ fixed and take $q$ to be
$\epsilon$ times the coefficient vector of the affine form defining $\psi$. The linear term in
the loss difference is $\epsilon a\langle R,\psi\rangle<0$ by \eqref{eq:corner-witness}, while the squared
term is $O(\epsilon^2)$.
\item \emph{The output weight vanishes and $q=sl_j$ with $s>0$.} In the normalized chart of
this plane, parent stationarity in amplitude and position gives $\varphi_R(T)=0$ and
$D\varphi_R(T)=0$. The negative definite face form implies $\varphi_R(T')<0$ at every
sufficiently close distinct plane. First choose such a $T'$. Then keep $s$ fixed and take a
sufficiently small positive output weight. The linear term again dominates the squared term.
Both perturbations can be arbitrarily small.
\item\label{case:zero-pair} \emph{Both factors vanish.} Fix one of the nearby planes in the second case. Choose a
positive output weight and an incoming scale both of order $\sqrt\epsilon$. The linear term in
the inserted output is negative of order $\epsilon$ and the squared term is $O(\epsilon^2)$.
\end{enumerate}
These cases also cover simultaneous losses of several copies, since we need to vary only one.
We used actual differences of the loss where a Hessian need not exist. Thus $\mathcal F$ is
relatively closed in $\mathcal M_m$. Being connected and relatively open as well, it is a whole
connected component. In particular the argument rules out a connection through any other local
minima, even those outside the split family.

\subsection{Counting with and without labels}
\outlineat{2}{\thesubsection. Counting with and without labels}
\label{sec:counting}
There are $m!/(m-k)!$ injections assigning positive labels to the $k$ distinct planes. Each
remaining label can go to any one of them, yielding at least $m!k^{m-k}/(m-k)!$ labeled
components. The union of all permuted copies of $\mathcal F$ is a finite union of relatively
open and closed sets. Its image in the quotient is therefore open and closed, and connected
since it is the image of $\mathcal F$ alone. Permutations identify precisely the assignments
with the same multiplicities on the same
geometric planes. Hence the number of these quotient components for $N_k$ is the number of ordered positive compositions,
\[
 \#\{(m_1,\ldots,m_k)\in\mathbb N^k:m_j\ge1,\ \sum_j m_j=m\}=\binom{m-1}{k-1}.
\]
The functions for different $k$ have different numbers of effective planes. Summing over $k$ gives $2^{m-1}$ as a lower bound.

\subsection{Topology and constant-loss paths}
\outlineat{2}{\thesubsection. Topology and constant-loss paths}
\label{sec:paths}
To identify the topology, within a fixed assignment the permutations that preserve the family
can only permute the negative copies of each plane. The family modulo that subgroup maps
homeomorphically to its full quotient image, since saturating a relatively open set by the
remaining permutations gives a relatively open set.

For a group with $h$ negative copies, sorting their amplitudes alone would lose track of the
associated scales at a tie. Encode the unordered pairs by the monic polynomial
\[
 \prod_{i=2}^{h+1}\bigl(\zeta-\log|B_{ji}|-\mathrm i\log s_{ji}\bigr).
\]
Its $h$ nonleading coefficients identify this quotient with $\mathbb C^h$. Indeed the map is
continuous and bijective. On a convergent sequence of coefficients the roots are bounded, and
every subsequential multiset limit is the unique root multiset of the limiting polynomial. This
proves continuity of the inverse, also at repeated roots. The positive unit contributes its own
log scale in $\mathbb R$. Taking products gives $\mathbb R^{k+2(m-k)}=\mathbb R^{2m-k}$.

Appendix~\ref{sec:convergence} gives an open attraction tube around each split with exactly one positive
copy per group. The flow commutes with permutations, so the open sets descend to the quotient.

To reach a common closure point at fixed $k$, first rescale each unit continuously to balance
while keeping its amplitude fixed. Then shrink the negative magnitudes to zero and adjust the
positive amplitude of each group to preserve its sum. For a balanced representative,
\[
 q=\sqrt{|B|/\norm{l}}\,l,\qquad a=\operatorname{sgn}(B)\sqrt{|B|\norm{l}}.
\]
A disappearing pair therefore tends to $(0,0)$. At the endpoint only the balanced parent and
$m-k$ zero pairs remain, independent of the composition modulo permutations. Each zero pair
contributes an output of second order in a parameter perturbation, so the endpoint is
stationary. Case~\ref{case:zero-pair} of Appendix~\ref{sec:boundary} proves it fails local minimality when $m>k$. Concatenating one path with the
reverse of another connects their starting points through stationary parameters. The output
remains $N_k$ throughout.

\paragraph{The three-unit path.}\label{par:example}
Return to the open circle in Figure~\ref{fig:split-path}. Fix the labels of the
positive units on $P$ and $Q$. The two paths meet at the same balanced
parent with a zero pair. For general $k$ we may likewise align the
positive labels before joining the paths.

To exhibit descent at the three-unit endpoint, let $R=N_2-f$ and
$\psi=(y_1+y_2-19/10)_+$ as in \eqref{eq:corner-witness}, with
affine coefficient vector $b_\psi$ in the original input coordinates. Replace
the zero pair by
\[
  a=-\sqrt{\epsilon\norm{b_\psi}},\qquad
  q=\sqrt{\epsilon/\norm{b_\psi}}\,b_\psi .
\]
This preserves balance and adds $-\epsilon\psi$. Integrating over
$r=2-y_1-y_2$ gives
$\norm{\psi}_2^2=\int_0^{1/10}r(1/10-r)^2\,dr=1/120000$. Hence
\[
  \Delta\mathcal L=-\epsilon\anglep{R}{\psi}+\epsilon^2/240000<0
  \qquad\text{for }0<\epsilon<240000\anglep{R}{\psi}
\]
by Lemma~\ref{thm:corner-test}. Thus the connecting path leaves the minimum set
at its shared endpoint. The relative closedness argument in
Appendix~\ref{sec:boundary} excludes every other route in that set.

\subsection{Fixing the imbalances of the flow}
\outlineat{2}{\thesubsection. Fixing the imbalances of the flow}
\label{sec:imbalances}
For $z\in\mathbb R^m$ put
\[
 \mathcal B(z)=\{\theta:a_i^2-\norm{q_i}^2=z_i,\ 1\le i\le m\}.
\]
In the smooth tubes each of these quantities is conserved by gradient flow~\citep{du}, since positive
homogeneity gives $a_i\partial_{a_i}\mathcal L=q_i^\top\nabla_{q_i}\mathcal L$.

\begin{corollary}
\label{thm:fixed-imbalances}
On every $\mathcal B(z)$ the same lower bound $m!k^{m-k}/(m-k)!$ holds for the number of
labeled components realizing $N_k$. When all entries of $z$ are equal, the bound after
permutation is again $\binom{m-1}{k-1}$. These statements hold both for local minima of the
restricted loss and for ambient local minima intersected with the slice. The components attract
relatively open sets under gradient flow.
\end{corollary}

\begin{proof}
For $B\ne0$, the constraint $B^2/s^2-s^2\norm{l}^2=z_i$ determines a unique positive scale smoothly through
\[
 s^2=\frac{\sqrt{z_i^2+4\norm{l}^2 B^2}-z_i}{2\norm{l}^2}.
\]
Thus the effective coordinates form local coordinates on the slice. The $m-k$ free magnitudes
parametrize the connected labeled family there. The restricted Hessian has precisely these
tangent directions as its kernel, since the ambient Hessian is positive semidefinite and the
slice removes each rescaling direction. The normal gradient argument therefore gives local
exhaustiveness for restricted minima as well. The attraction tubes intersect the invariant
slice in relatively open neighborhoods.

The boundary descent tests can be performed within the slice. In case 1 take
$a=-\sqrt{z_i+\norm{q}^2}$ for the perturbed $q$, since $z_i>0$. In case 2 use a positive $a$
and the perturbed orientation with $\norm{q}=\sqrt{a^2-z_i}$, since $z_i<0$. In case 3,
$z_i=0$. Fix the nearby form $l=l_{T'}$ from case 2 and take
\[
 q=\sqrt{\epsilon/\norm{l}}\,l,\qquad a=\sqrt{\epsilon\norm{l}}.
\]
Using the original coefficient norm gives $a=\norm{q}$ and output $\epsilon(l)_+$. Hence
relative closedness persists. The permutation count applies when the entire group acts on the
slice.
\end{proof}

Discrete descent need not preserve these imbalances. The common step bound of
Appendix~\ref{sec:conditioning} concerns selected representatives. Arbitrary choices of scales or negative
amplitudes need not admit that bound.

\subsection{Removing scales as well as labels}
\outlineat{2}{\thesubsection. Removing scales as well as labels}
\label{sec:quotient}
Fixing an imbalance selects one scale for each nonzero pair. We now
forget scale altogether. This removes one coordinate per unit and
leaves the unordered negative magnitudes on each plane.

\begin{corollary}[Components modulo both symmetries]
\label{cor:quotient}
On the set $\mathcal M_m$ of all local minima, identify unit permutations and
independent positive rescalings $(a_i,q_i)\mapsto(a_i/c_i,c_iq_i)$,
where $c_i>0$ and $q_i$ includes the bias. In the quotient topology, each
$N_k$ in Theorem~\ref{thm:components} still accounts for at least $\binom{m-1}{k-1}$
connected components. The component indexed by $(m_1,\ldots,m_k)$
is homeomorphic to
\[
  \prod_{j=1}^k C_{m_j-1},\qquad
  C_h=\{(u_1,\ldots,u_h)\in\mathbb R^h:0<u_1\le\cdots\le u_h\},
  \qquad C_0=\{\ast\}.
\]
In particular, the lower bound $2^{m-1}$ persists after both identifications. In the three-unit example the two components have
coordinates $C_1\times C_0$ and $C_0\times C_1$.
\end{corollary}

\begin{proof}
Fix the labeled family $\mathcal F$ from Appendix~\ref{sec:boundary}. Each rescaling is an
invertible loss-preserving map with continuous inverse. It preserves
$\mathcal M_m$ and fixes $\mathcal F$ setwise. Thus the finite union of permuted
copies of $\mathcal F$ is saturated for both actions. It is relatively open and
closed by Appendix~\ref{sec:boundary}. Its quotient image is therefore open and closed,
and is connected as the image of $\mathcal F$ alone. Distinct multiplicity lists
give disjoint images because neither action changes the number of units on
a given geometric plane.

Fix the parent forms $l_j$ and amplitudes $A_j$. On each labeled
family write $q_i=s_il_j$ with $s_i>0$. Within each group, sort the
negative copies by their magnitudes $|a_i|s_i$. These order statistics are
continuous even at ties. Taken together they define a continuous invariant
map on the saturated union, since its distinct labeled families are
relatively open. It descends to the quotient and has a continuous inverse.
Indeed, use unit scales in a fixed label order, assign the negative weights
$-u_i$ within each group, give its positive copy the weight
$A_j+\sum_i u_i$, and project to the quotient.
\end{proof}

This identification concerns the topology of local minima. The Euclidean
flow and the Hessian bounds in Theorems~\ref{thm:attraction} and~\ref{thm:conditioning} refer to the original
parameter space.

It remains to construct a single target satisfying \eqref{eq:corner-witness} and both parent curvature
conditions for all $k$. The sign in \eqref{eq:corner-witness} will come from the same corner of the square
that supplies one of the small parents.

\section{A base polynomial for corners and transverse planes}
\outlineat{1}{\thesection. A base polynomial for corners and transverse planes}
\label{sec:base-polynomial}
We now construct the single polynomial target $f$ in two stages: this section builds a strongly
convex two-dimensional base polynomial in $y$, and Appendix~\ref{sec:target} adds a small
$x$-dependent polynomial perturbation. Figure~\ref{fig:parent-geometry} illustrates the two parent geometries
in the rescaled unit-cube coordinates of Appendix~\ref{sec:moving-plane}. For $k=1,2,3$ the parent units
occupy disjoint corner triangles in the last two coordinates (panel (a), enlarged for
visibility). For $k\ge4$ we combine three transverse units near the opposite corner (panel (a))
with $k-3$ planes packed into a thin, tilted strip along the first coordinate (panel (b),
magnified in width); the varying slice length gives these planes distinct slopes, and we call
this ordered collection of graphs the \emph{fan}. To support both regimes simultaneously, our
base polynomial must smooth the three transverse hinges so that their break segments retain
strictly negative residuals, match fifteen moments to cancel the error in first variations of
the original transverse units and in pairings with affine fan hinges, and install three
isolated corner minima outside the transverse active region. The transverse face terms in the
second variation are retained.

On $Y=[0,1]^2$ let $P_j$ be the polynomials in $y$ of total degree at most $j$, and put $z=(1,y_1,y_2)^\top$. We use three fixed transverse hinges
\[
 l_i(y)=1-y_1/a_i-y_2/b_i,\qquad I_i=\ind_{\{l_i>0\}},\qquad G=\sum_{i=1}^3(l_i)_+,
\]
where $(a_i,b_i)$ in order are $(1/5,4/5)$, $(1/2,1/2)$ and $(4/5,3/10)$. Set
$Q=(y_1^2,y_1y_2,y_2^2)^\top$ and form the column
$V=(z^\top,Q^\top,I_1z^\top,I_2z^\top,I_3z^\top)^\top$. The first six entries of $V$ span
$P_2$. Their moments will remove the transverse approximation error from every fan variation.
The other nine test each transverse unit on its own active triangle. Strict inequalities on the
three segments and in the free corners must survive the moment corrections.

\begin{proposition}[Transverse moments and corner minima]
\label{thm:transverse-moments}
For every $\varepsilon_0>0$ there is a polynomial $g(y)$, strongly convex on a neighborhood of $Y$, such that
\begin{equation}
  \label{eq:base-moments}
 \norm{g-G}_\infty<\varepsilon_0,\qquad \int_Y(G-g)V\,dy=0.
\end{equation}
On the union of the three closed segments $\{l_i=0\}\cap Y$ we have $g>G$.

For target $g$ on the full cube, each corner $v$ in $\{(0,1),(1,0),(1,1)\}$ admits a positive
unit $U_v$ with $\norm{U_v}_\infty<\varepsilon_0$. The three supports are disjoint and are
contained in $\{l_1<0,l_2<0,l_3<0\}$. Their planes cut the interior and are pairwise
nonparallel. The sum of any nonempty subset is a strict local minimum in effective coordinates,
with positive definite loss Hessian and strictly negative face forms on nonzero affine traces.
These minima, their geometric properties and both definiteness conclusions persist under
sufficiently small uniform perturbations of the target by continuous functions of $(x,y)$.
\end{proposition}

\begin{proof}
The construction first smooths the piecewise affine function $G$. Smoothing raises its value
along the three break segments, as required for the face forms, but spoils the moments. We give
ourselves fifteen affine coefficients on five cells to correct those moments. A second
smoothing creates the corner profiles. Only at the end do we approximate by a polynomial.

\paragraph{An invertible moment matrix.}\label{par:cells}
Label open cells by the three bits $C=(I_1,I_2,I_3)$ in their interiors. There are seven cells,
all codes except $101$. Indeed, the lines meet pairwise at the three distinct interior points
\[
 p=(1/10,2/5),\qquad q=(8/25,9/50),\qquad r_0=(4/29,36/145)
\]
for pairs $12,23,13$, respectively. Table~\ref{tab:cells} lists the vertices of the five cells
used below, with $A_i=(a_i,0)$ and $B_i=(0,b_i)$. The remaining cells contain
neighborhoods in $Y$ of $(0,0)$ and $(1,1)$.

\begin{table}[!htbp]
  \centering
  \caption{Cyclic order of the vertices in the five cells used to form $M$.}
  \label{tab:cells}
  \begin{tabular*}{\linewidth}{@{\extracolsep{\fill}}lccccc@{}}
    \toprule
    Cell $C$ & $001$ & $010$ & $011$ & $100$ & $110$ \\
    \midrule
    Vertices & $A_2,A_3,q$ & $q,p,r_0$ & $A_1,A_2,q,r_0$ & $p,B_1,B_2$ & $r_0,p,B_2,B_3$ \\
    \bottomrule
  \end{tabular*}
\end{table}

Stack $\int_C zV^\top\,dy$ for these five cells in the order of Table~\ref{tab:cells} to obtain a $15$ by $15$ matrix $M$. To verify its rank, let
\[
 K_C=\int_C zz^\top\,dy,\qquad D_C=K_C^{-1}\int_C zQ^\top\,dy.
\]
Each $K_C$ is positive definite since a nonzero affine function cannot vanish on an open cell.
Multiplying each block row by $K_C^{-1}$ gives
$[\,\mathrm{Id},D_C,C_1\mathrm{Id},C_2\mathrm{Id},C_3\mathrm{Id}\,]$. The five rows
$(1,C_1,C_2,C_3)$ have rank four, with unique relation up to scale $(1,0,-1,-1,1)$. Applying
this relation to the block rows annihilates all columns except the three for $Q$. Thus it
suffices to check the invertibility of
\[
 D_{001}-D_{011}-D_{100}+D_{110}\equiv
 \begin{pmatrix}77&43&41\\14&18&27\\5&53&27\end{pmatrix}\pmod{101}.
\]
The displayed determinant is $78$ modulo $101$. To reproduce the entries, split each
quadrilateral along its first-to-third diagonal. On a triangle with vertices $a,b,c$,
substitute $y=a+u(b-a)+v(c-a)$ into each monomial. Replace $u^i v^j$ by
$|\det(b-a,c-a)|\,i!j!/(i+j+2)!$ and sum over the triangles. The five $\det K_C$ reduce to
$99,78,87,67,63$ in order, so all inverses exist modulo $101$. This computation also gives
$\det M\equiv73\pmod{101}$.

\paragraph{Two smoothing scales.}
The affine functions $L_C=\sum_i C_i l_i$ satisfy $G=\max_C L_C$, with a unique winner inside each cell. Choose a small $\eta>0$ and put
\[
 \sigma=\eta^{2/3},\qquad\mu=\eta^2,\qquad d=\eta/10.
\]
For $t>0$ and a vector $a$ of inputs write $\mathcal M_t(a)=\mathbb E\max_j(a_j+tZ_j)$, with
$Z$ having a fixed smooth centrally symmetric probability density supported in the closed unit
ball and positive throughout its interior, in the appropriate dimension. This convolution is
smooth, convex and coordinatewise nondecreasing. It lies between $\max_j a_j$ and $\max_j
a_j+t$ by Jensen's inequality and the support bound. If one entry leads by more than $2t$, it
returns that entry exactly.

Replace $L_{000}$ by $-\eta$, keep $L_{111}$ fixed, and add $u_C^\top z$ to each of the five
listed planes. Denote the result of applying $\mathcal M_\sigma$ to these seven inputs by
$H_{\eta,u}$. For a corner $v$ in the proposition write $s_i=|y_i-v_i|$ on $Y$, extended
affinely beyond it. Take $c_v=(1,1)$ except at $(1,0)$, where $c_v=(1+\delta,1)$ for a small
fixed $\delta>0$ to be specified. Introduce the affine planes
\[
 J_v(y)=d-c_v^\top s+\mu(|s|^2-|y|^2)
\]
and set
\[
 g_{\eta,u}=\mathcal M_{\mu/2}\bigl(H_{\eta,u},(J_v)_v\bigr)+\mu|y|^2.
\]
Convexity and coordinatewise monotonicity of the outer smoothing give $\nabla^2 g_{\eta,u}\succeq2\mu\,\mathrm{Id}$.

We first quantify the error before adjusting the moments. Smoothing the seven original planes
changes their maximum by at most $\sigma$, and only where two planes differ by at most
$2\sigma$. All pairs have distinct slopes, so these strips have total area $O(\sigma)$.
Lowering the empty cell plane costs at most $\eta$ uniformly. Since $H_{\eta,0}\ge-\eta$ and
$J_v\le d+2\mu$, the second smoothing and the final quadratic cost $O(\eta)$ uniformly.
Consequently
\[
 \norm{g_{\eta,0}-G}_1=O(\eta+\sigma^2),\qquad \norm{g_{\eta,0}-G}_\infty=O(\eta+\sigma).
\]

\paragraph{Exact moments and a strict margin.}
For $F_\eta(u)=\int_Y(g_{\eta,u}-G)V\,dy$ we have $D_u F_\eta(u)\to M^\top$ as
$(\eta,u)\to(0,0)$ with $\eta>0$. Indeed, off the cell boundaries and the corners, the first
smoothing eventually selects the original winning index and the second selects $H_{\eta,u}$,
since the limiting corner planes are strictly negative there. All smoothing partial derivatives
lie in $[0,1]$, so dominated convergence applies. On a sufficiently small fixed closed ball
about zero and for all small $\eta$, the map $u\mapsto u-(M^\top)^{-1}F_\eta(u)$ thus has
Lipschitz constant at most $1/2$. Its value at zero is $O(\eta+\sigma^2)$, so it maps the ball
into itself. Its fixed point satisfies
\[
 F_\eta(u)=0,\qquad |u|=O(\eta+\sigma^2)=o(\sigma).
\]
Write $\widehat g=g_{\eta,u}$ at this point. It converges uniformly to $G$ since the smooth maxima are 1-Lipschitz in the input sup norm.

Every point of each closed segment $\{l_i=0\}\cap Y$ has at least two original winning indices
$a,b$, by adjacency and passage to limits at endpoints and intersections. Keeping just these
two entries in the first maximum and using the outer Jensen bound gives
\[
 \widehat g(y)-G(y)\ge\tfrac12\sigma\,\mathbb E|Z_a-Z_b|-O(\eta+|u|)\ge c\sigma
\]
for some $c>0$ independent of the point. Here the minimum of the positive expectations over
finitely many pairs is positive. The moment adjustment therefore preserves the strict sign on
all three segments.

\paragraph{Local corner profiles.}
All $l_i$ are strictly negative at each selected corner. On $s_1+s_2\le2d$ the first smoothing
therefore returns $-\eta$ exactly for small $\eta$. For $0<\delta<1/4$ the plane $J_v$ there is
at least $d-2d(1+\delta)-2\mu$, while the other corner planes are bounded above by a fixed
negative constant. This gives a lead exceeding $\mu$ and hence
\[
 \widehat g=d-c_v^\top s+\mu|s|^2\qquad(s_1+s_2\le2d).
\]
At this corner choose $F,D_1,D_2>0$ satisfying
\[
 c_{vi}D_i-\tfrac45\mu D_i^2=F\quad(i=1,2),\qquad
 F+\tfrac1{10}\mu(D_1^2+D_2^2)=d.
\]
In variables $(F,D_1,D_2)/d$ the system at $\mu d=0$ is invertible and linear. The implicit
function theorem gives $F/d\to1$ and $D_i/d\to1/c_{vi}$. Set $t_i=s_i/D_i$ and use the unit
$(F(1-t_1-t_2))_+$. Its support lies in the stated corner region.

Let $\Delta=\{t_i\ge0,\ t_1+t_2\le1\}$ and let $B$ be its edge $t_1+t_2=1$. Use normalized
uniform expectations on each, with an independent uniform $x\in[0,1]$. On the active set the
residual is
\[
 r=\mu\sum_{i=1}^2 D_i^2\bigl(\tfrac45 t_i-\tfrac1{10}-t_i^2\bigr).
\]
Each summand is orthogonal to $1,t_1,t_2$ by $\mathbb E_\Delta t_1^a t_2^b=2a!b!/(a+b+2)!$, and
to $x$ by independence. This is stationarity in all four affine coefficients.

On $B$ put $w=t_1-1/2$, $\xi=x-1/2$ and $\rho=D_2^2/D_1^2$.
The intercepts can be unequal. Direct substitution gives
\[
 \frac{r}{\mu D_1^2}
  =(1+\rho)(1/20-w^2)+(\rho-1)w/5 .
\]
For $v=(1,w,\xi)^\top$ the normalized trace matrix is
\[
 \mathbb E_B\!\left[\frac{r}{\mu D_1^2}vv^\top\right]=
 \begin{pmatrix}
 -(1+\rho)/30&(\rho-1)/60&0\\
 (\rho-1)/60&-(1+\rho)/120&0\\
 0&0&-(1+\rho)/360
 \end{pmatrix}.
\]
The first entry is negative and the leading two-by-two determinant is $\rho/900$.
Thus the matrix is negative definite for every $\rho>0$.
For $\rho=1$ this reduces to the diagonal matrix with entries
$-1/15,-1/60,-1/180$. Here $w,\xi$ are independent centered uniforms
with second and fourth moments $1/12,1/80$. These three basis
functions span the affine traces on $B$.

For an affine coefficient variation $q$ written in $(x,t)$, the Hessian divided by the active volume $D_1D_2/2$ is
\[
 \mathbb E_\Delta q^2+\frac2F\mathbb E_B r q^2.
\]
Indeed, at fixed $x,t_1$, integration across the face in $t_2$ contributes $1/F$ and the change
of variables contributes $D_1D_2$. To control the negative face term, at fixed $x$ write
$q=a+b(t_1+t_2)+c(t_1-t_2)$, where $a$ may depend on $x$. The same simplex
moments give
\[
 3\mathbb E_{\Delta}(q^2\mid x)-\mathbb E_B(q^2\mid x)
       = (2a+b)^2/2+c^2/6 .
\]
Averaging over $x$ gives $\mathbb E_B q^2\le3\mathbb E_\Delta q^2$.
The normalized Hessian is therefore at least
$(1-6\norm{r}_{\infty,B}/F)\mathbb E_\Delta q^2$, which is strictly
positive for nonzero variations since $\norm{r}_{\infty,B}/F=O(\mu d)$.

The supports have positive
separation, which persists in a neighborhood, so the Hessian for any subset is block diagonal.
The two opposite corners $(0,1),(1,0)$ give distinct limiting absolute normal ratios
$1,1+\delta$. The third corner has a different relative sign. All three planes thus remain
pairwise nonparallel.

\paragraph{Polynomial approximation with the moments fixed.}
For each fixed small $\eta$, the gradient in effective coefficients is continuously
differentiable jointly in those coefficients and the continuous target with its sup norm. The
target derivative consists of integrals against affine functions times active indicators,
continuous in operator norm by $L^1$ continuity of those indicators. The implicit function
theorem and continuity of the Hessian and face forms preserve the corner minima and all strict
properties under small uniform perturbations. The continued units can be taken separately
because their supports remain disjoint. For targets depending only on $y$, local uniqueness and
reflection $x\mapsto1-x$ force the continued units to be independent of $x$.

Approximate $\widehat g$ in $C^2(Y)$ by polynomials. For example, derivatives of tensor
Bernstein polynomials up to order two are Bernstein averages of scaled finite differences with
prefactors tending to one. The differences converge uniformly to the corresponding derivatives
by uniform continuity, giving the asserted approximation. The map $p\mapsto\int_Y pV\,dy$ on
polynomials is onto $\mathbb R^{15}$. Otherwise a nonzero linear combination of the entries of
$V$ would vanish in $L^2(Y)$ by polynomial density, contradicting invertibility of $M$. Fix
polynomial preimages of the standard basis and subtract the moment errors times these
preimages. The correction tends to zero in $C^2$. With $\eta$ first sufficiently small and the
approximation then sufficiently accurate, the corrected polynomial retains a positive Hessian
on $Y$, hence on a neighborhood, and a margin at least $c\sigma/2$ on the segments. The
original caps have height $O(d)$, so their continuations $U_v$ and the approximation error in
\eqref{eq:base-moments} satisfy the required sup bounds.
\end{proof}

\paragraph{An explicit polynomial right inverse.}\label{par:moments}
The correction can be made with polynomials of degree at most four.
We give the calculation also for the cubic moment conditions needed in
Appendix~\ref{sec:target}.

List monomials by increasing total degree, breaking ties by decreasing power
of $y_1$. For $d=2,3$ form a column $V_d$ from the monomials through degree
$d$, followed by $I_1z,I_2z,I_3z$ in that order. Thus $V_2=V$.
Let $b_N$ list the first $N$ monomials in the same order.
Table~\ref{tab:moment-matrices} gives the determinants of the two square moment matrices.

\begin{table}[!htbp]
  \centering
  \caption{Moment matrices for the two polynomial degrees.}
  \label{tab:moment-matrices}
  \begin{tabular}{@{}cccc@{}}
    \toprule
    $d$ & $N=\dim P_d+9$ & $\deg b_N$ &
    $\det\!\left(\int_Y V_d b_N^\top\,dy\right)\pmod{101}$ \\
    \midrule
    $2$ & $15$ & $4$ & $95$ \\
    $3$ & $19$ & $5$ & $51$ \\
    \bottomrule
  \end{tabular}
\end{table}

For a direct way to reproduce the table, multiply each row monomial by
the column monomial. For the product $y_1^a y_2^b$ use
\[
 \frac{1}{(a+1)(b+1)}\quad\text{on }Y,\qquad
 \frac{a_i^{a+1}b_i^{b+1}a!\,b!}{(a+b+2)!}
       \quad\text{on }\{I_i=1\}.
\]
The second formula scales the unit simplex. All denominators are invertible
modulo $101$, so ordinary elimination over this field gives the table.
The \hyperref[par:cells]{cell matrix $M$} used piecewise affine corrections. These matrices pair the prescribed
moments with global monomials. The first row of the table gives all
fifteen preimages used in the proof of Proposition~\ref{thm:transverse-moments}.
The second row will set the degree of the correction involving $x$.

\section{One polynomial target for every width}
\outlineat{1}{\thesection. One polynomial target for every width}
\label{sec:target}
To produce parents of every width $k\ge4$ from a single polynomial, we need the graph moments
to match the quadratic fit after integrating over $Y$. No pointwise identity on individual
slices is required. The natural slicewise target---a quadratic truncated at the left edge of
the tilted strip and divided by the varying slice length---is neither smooth nor a polynomial.
However, because each fan plane is an affine graph over $Y$, integrating first in $x$ reduces
this continuum of moment conditions to finitely many polynomial moments in $y$. We therefore
track two versions of the slicewise quadratic: the full quadratic governs moving-graph
identities, while the truncated quadratic defines the approximation error to be minimized and
controls variations of the transverse planes, which cross both sides of the strip edge.
Projecting the reciprocal slice length onto degree-4 polynomials and adding two polynomial
moment corrections will turn this construction into one strongly convex polynomial. Write
\[
 L=\ell(1+\beta y_1),\qquad b=1-L,\qquad F=\frac{(x-b)^2}{L},
 \qquad W=\frac{(x-b)_+^2}{L},\qquad 0<\beta,\ell<\tfrac1{10}.
\]
Let $p$ be the orthogonal projection of $1/L$ onto $P_4$ in $L^2(dy)$. As $\beta\downarrow0$,
$\ell p$ tends uniformly to 1 by continuity of the projection and equivalence of norms on
$P_4$. Fix $\beta>0$ small enough that $p>0$ for every $\ell$ under consideration.

Put $P=(x-b)^2p(y)$ and define
\[
 D_j(y)=\int_0^1(x-\tfrac12)^j(W-P)\,dx,\qquad j=0,1.
\]
The integral includes the contribution of $-P$ on $x<b$. Choose polynomials $p_0,p_1$ in $y$ with
\begin{equation}
  \label{eq:correction-moments}
 \begin{aligned}
 p_0&\perp P_2,\quad &\int (D_0-p_0)I_i z\,dy&=0,\\
 p_1&\perp P_3,\quad &\int (D_1-p_1/12)I_i z\,dy&=0
 \end{aligned}
 \qquad (1\le i\le3).
\end{equation}
Indeed, a polynomial and a linear combination of the nine components of the $I_i z$ can sum to
zero almost everywhere only when all terms vanish. On either side of a generic point of $l_i=0$
we have polynomial identities on open cells. Subtracting their polynomial extensions shows that
the affine coefficient of $I_i$ vanishes identically. This applies to each $i$. Hence the
moment map against a basis of $P_3$ and the nine components is onto in $L^2(dy)$. Its image on
polynomials is a dense linear subspace of a finite-dimensional space, so it too is onto.

The \hyperref[par:moments]{moment calculation} in Appendix~\ref{sec:base-polynomial} makes the degree bound explicit.
In the two systems of Table~\ref{tab:moment-matrices}, prescribe zero on the polynomial
rows and the triangle moments of $D_0$ and $12D_1$, respectively.
This solves \eqref{eq:correction-moments} with $\deg p_0\le4$ and $\deg p_1\le5$.

With $g$ from Proposition~\ref{thm:transverse-moments}, take
\begin{equation}
  \label{eq:target}
 f(x,y)=g(y)+\lambda\bigl(P(x,y)+p_0(y)+(x-\tfrac12)p_1(y)\bigr).
\end{equation}
The perturbation in \eqref{eq:target} has degree at most six. This bound
places no restriction on the degree of $g$.
For each fixed $\ell$ and all sufficiently small $\lambda>0$ this polynomial is strongly convex
on a neighborhood of the box. Indeed, $f_{xx}=2\lambda p$ has a positive lower bound
proportional to $\lambda$, the mixed derivatives are $O_\ell(\lambda)$, and the Schur
complement of $f_{xx}$ is $\nabla^2 g+O_\ell(\lambda)$ uniformly on the box. Compactness gives
the neighborhood. Since $f\to g$ uniformly, the three cap minima persist with their strict
trace inequalities and disjoint supports. Any $k$ of them give a local minimum for $1\le
k\le3$, since the individual loss improvements add throughout a neighborhood of the parameters.

\subsection{What a moving graph sees}
\outlineat{2}{\thesubsection. What a moving graph sees}
\label{sec:moving-graph}
The two quadratics play different roles. Graph variations can use $F$ on the whole cube.
Changes to a transverse plane see both sides of $b$, and must use the truncated function $W$.
The second identity below accounts for that distinction.

\begin{lemma}[Two moment identities]
\label{thm:moment-identities}
For every affine $T(y)$ with values in $(0,1)$ and every $H=\sum_{i=1}^3 I_i q_i$ with $q_i$ affine in $(x,y)$,
\begin{align}
 \langle(x-T)_+,f-G-\lambda F\rangle&=0,\label{eq:graph-orthogonality}\\
 \langle H,G+\lambda W-f\rangle&=0.\label{eq:transverse-orthogonality}
\end{align}
In particular, for every $q\in P_1$,
\begin{equation}
  \label{eq:trace-identity}
 \int(f-G-\lambda F)(T(y),y)q(y)^2\,dy=0.
\end{equation}
\end{lemma}

\begin{proof}
Integrating $(x-T)$ against $1$, $x-\tfrac12$, and $(x-b)^2$ from $T$ to $1$ gives polynomials
in $y$ of degrees at most $2,3,4$, respectively. Pair these with $g-G+\lambda p_0$, $\lambda
p_1$, and $\lambda(p-1/L)$. The moments \eqref{eq:base-moments} and \eqref{eq:correction-moments} and the projection
defining $p$ give \eqref{eq:graph-orthogonality}. Twice differentiating the identity along $T+tq$ gives
\eqref{eq:trace-identity} by the fundamental theorem of calculus, since the residual in \eqref{eq:graph-orthogonality} is
continuous and the graphs stay interior for small $|t|$. For \eqref{eq:transverse-orthogonality}, write $q_i$ as a
linear combination of the components of $z$ and $x-\tfrac12$. Now use the moments of $g-G$
against $I_i z$, \eqref{eq:correction-moments}, and $\int_0^1(x-\tfrac12)^2\,dx=1/12$.
\end{proof}

\subsection{The test at the upper corner}
\outlineat{2}{\thesubsection. The test at the upper corner}
\label{sec:corner-test}
It remains to verify the global boundary-exclusion hypothesis \eqref{eq:corner-witness} from
Appendix~\ref{sec:components} for the same target \eqref{eq:target}. The sign in \eqref{eq:corner-witness} depends on
the integral over a fixed triangle near the upper-right corner $(1,1)$, where the positive
corner cap built in Proposition~\ref{thm:transverse-moments} occupies only a vanishing fraction of the
triangle during the smoothing construction. Because every parent $N_k$ is a sum of positive
hinges, a negative inner product with $f$ automatically yields the uniform residual bound
across all $k$.

\begin{lemma}
\label{thm:corner-test}
The choices in Proposition~\ref{thm:transverse-moments} and \eqref{eq:target} can be made with $\langle f,\psi\rangle<0$. In particular
\[
 \inf_{k\ge1}\langle N_k-f,\psi\rangle>0.
\]
\end{lemma}

\begin{proof}
Return to the two smooth maxima in Proposition~\ref{thm:transverse-moments}. Set $t=2-y_1-y_2$. On $0\le
t\le1/10$ both $y_i\ge9/10$. Every nonempty original plane $L_C$ there is below zero by a fixed
margin. The moment adjustment $u=O(\eta+\sigma^2)$ tends to zero, so the first smoothing
selects $-\eta$ exactly. The planes of the two other corners are bounded above by a fixed
negative constant. At $(1,1)$ the corner formula gives
\[
 J_{(1,1)}=\eta/10-t+\mu(2t-2)\le\eta/10-t.
\]
For $2\eta\le t\le1/10$ the leading entry $-\eta$ beats the alternatives by more than $\mu$ and
the second smoothing is exact. Thus $\widehat g=-\eta+\mu|y|^2$ there. On $0\le t<2\eta$ we
have $|\widehat g|=O(\eta)$ and the area is $2\eta^2$. Since $\mu=\eta^2$,
\[
 \langle\widehat g,\psi\rangle=-\eta I+O(\eta^2 I+\eta^3).
\]
First take $\eta$ small enough for this to be below $-\eta I/2$ as well as for the
earlier choices. With this $\eta$ fixed, take the moment-corrected polynomial within $\eta/8$
of $\widehat g$ in supremum norm. After fixing $\ell$, take $\lambda$ sufficiently small for
$\norm{f-g}_\infty\le\eta/8$. These are compatible with the previous successive choices and are
independent of $k,m$. Hence $\langle f,\psi\rangle<-\eta I/4$. Every parent $N_k$ is a sum of
positive hinges, which gives the uniform bound.
\end{proof}

\section{Finding an interior minimum for every fan size}
\outlineat{1}{\thesection. Finding an interior minimum for every fan size}
\label{sec:interior-minimum}
Fix $k\ge4$ and put $n=k-3$. To build a parent of width $k$, we first fit $W$ on each $x$-slice
using the one-dimensional mesh from \citet[Appendix~A.5]{yarotsky}. The resulting reference
network fails stationarity in the transverse parameters because the unapproximated interval
between the onset of $W$ and the first fan hinge leaves a residual that couples the fan to the
three transverse planes. Below we define a compact parameter box around this reference fan, pay
for the onset coupling using the transverse energy on the slab where every fan unit is
inactive, and prove that---for one fixed target, uniformly in $n$---every competitor in the box
with loss at most the reference loss lies in its interior and has pairwise nonparallel planes
and negative face forms.

\subsection{Reference planes and perturbations}
\outlineat{2}{\thesubsection. Reference planes and perturbations}
\label{sec:perturbations}
On an interval $[a,a+w]$ let $B$ be the best affine approximation in $L^2$ to $u^2$. For $v=u-a$ we have
\begin{equation}
  \label{eq:affine-fit}
 B(u)-u^2=v(w-v)-w^2/6,\qquad
 \int_a^{a+w}|B(u)-u^2|^2\,du=w^5/180.
\end{equation}
Indeed, the displayed residual has zero mean and is even about the midpoint, so it is
orthogonal to all affine functions. Squaring and integrating gives the stated error. The slope
of $B$ is $2a+w$.

At either endpoint the best affine fit has error $-w^2/6$. On a uniform mesh of size $h$, the
first affine fit therefore starts at zero if its left endpoint is $h/\sqrt6$. This fixes the
length of the initial interval on which all fan units vanish.

Set $c=1/\sqrt6$, $h=1/(n+c)$, $t_j=(j-1+c)h$ for $1\le j\le n+1$, so $t_{n+1}=1$. Take
\begin{equation}
  \label{eq:reference-planes}
 \begin{aligned}
 &T_j=b+Lt_j,\qquad A_1=(1+2c)h,\qquad A_j=2h\quad(2\le j\le n),\\
 &S_0=\sum_{j=1}^n A_j(x-T_j)_+,\qquad N_0=G+\lambda S_0.
 \end{aligned}
\end{equation}
In the variable $u=(x-b)/L$, write $S_0=Ls_0(u)$. On $[0,t_1]$ we have $s_0=0$. On each
$[t_j,t_{j+1}]$ it agrees with the affine fit in \eqref{eq:affine-fit}. The choice $t_1^2=h^2/6$ gives
the initial match. Successive fits agree at their common endpoint and their slopes equal
$\sum_{a\le j}A_a=t_j+t_{j+1}$. Thus on each slice the squared error against $W$ is
$L^3(t_1^5/5+nh^5/180)$.

To see why the transverse units must also move, vary only the constant
term of $l_i$ at the reference network \eqref{eq:reference-planes}. The loss derivative is
\[
 \langle N_0-f,I_i\rangle
   =\lambda\langle S_0-W,I_i\rangle
   =-\frac{\lambda t_1^3}{3}\int_Y I_i L^2\,dy<0 .
\]
The first equality uses \eqref{eq:transverse-orthogonality}. On each slice the fitted intervals have
zero mean error by \eqref{eq:affine-fit}, leaving the interval $0<u<t_1$ with error
$-Lu^2$ and $dx=L\,du$. Thus the exact moment corrections still leave a
descent direction at the reference network for every finite fan size.

We therefore allow all planes to vary, writing
\[
 N'=G'+\lambda S',\qquad G'=\sum_{i=1}^3(l_i+q_i)_+,\qquad
 S'=\sum_{j=1}^n A'_j(x-T'_j)_+.
\]
Primes denote perturbed quantities. Let $d_Y$ be the Euclidean norm of the combined
coefficients of the three affine forms $q_i(x,y)$. Each $T'_j$ is affine in $y$. Fix any
sufficiently small $0<\tau<\min\{\beta/10,1/100\}$ and restrict the parameters to
\begin{equation}
  \label{eq:parameter-box}
 d_Y\le d_0,\qquad \norm{T'_j-T_j}_\infty\le\tau\ell h,\qquad
 |A'_j-A_j|\le h/4\quad(1\le j\le n).
\end{equation}
This set is compact by equivalence of norms on affine functions. For $d_0$
sufficiently small the three transverse planes still cross the interior and have distinct
unoriented normals separated from the $x$-axis. The fan normals lie near that axis for small
$\ell$. The reference slopes in $y_1$ differ by at least $\ell\beta h$, and each changes by at
most $2\tau\ell h$ by evaluating the affine perturbation at opposite ends of a unit segment.
Thus no two planes are parallel.

On each slice put
\[
 u_j=(T'_j-b)/L,\qquad u_{n+1}=1,\qquad e_j=u_j-t_j,\qquad w_j=u_{j+1}-u_j.
\]
Here $e_{n+1}=0$, $|e_j|\le\tau h$, $u_1\ge(c-\tau)h$ and $(1-2\tau)h\le w_j\le(1+2\tau)h$. In particular, $b<T'_1<\cdots<T'_n<1$ everywhere. Define
\[
 \Phi(u_1,\ldots,u_n)=u_1^5/5+\sum_{j=1}^n w_j^5/180.
\]
Its gradient vanishes at the reference vector $t$ since the reference widths are equal and
$t_1^4=h^4/36$. Throughout the segment from $t$ to the perturbed vector, the second derivatives
of the individual fifth powers with respect to their lengths are bounded below by a positive
constant times $h^3$. Taylor's formula therefore yields
\begin{equation}
  \label{eq:mesh-coercivity}
 \Phi(u_1,\ldots,u_n)-\Phi(t)\ge c_1 h^3\left(e_1^2+\sum_{j=1}^n(e_{j+1}-e_j)^2\right).
\end{equation}
In the estimates below $c_i>0$ and $C<\infty$ are independent of $n,\ell,\lambda$ unless a
dependence is indicated. The constant $C$ can change between inequalities.

\subsection{How far a low-loss perturbation can move}
\outlineat{2}{\thesubsection. How far a low-loss perturbation can move}
\label{sec:displacement}
A change of the knot positions costs at least the amount in \eqref{eq:mesh-coercivity}. Two further terms
are needed to control the full network. A slab away from the fan detects motion of the
transverse planes, and the excess over each best affine fit detects errors in the accumulated
slopes.

Write $G'-G=H+R$ with $H=\sum_i I_i q_i$. Since $I_i$ depends only on $y$, the function $H$ is affine in $x$ on every slice. We have
\begin{equation}
  \label{eq:transverse-error}
 \norm{H}_\infty+\norm{\partial_x H}_\infty+\norm{R}_\infty\le C d_Y,\qquad
 \norm{R}_1\le C d_Y^2,\qquad \int_{x<1/2}H^2\,dx\,dy\ge c_2d_Y^2.
\end{equation}
For the $L^1$ bound, each hinge remainder is supported on $|l_i|\le C d_Y$, a strip of area
$O(d_Y)$ in the $y$-square. For the last bound, if $H$ vanishes almost everywhere on the slab,
subtract the two affine identities on cells adjacent across $l_i=0$ within the slab. This gives
$q_i=0$ as an affine form for each $i$. The result follows by compactness of the coefficient
unit sphere.

Let $B_j$ be the affine fit in \eqref{eq:affine-fit} on $[u_j,u_{j+1}]$. On a fixed slice write $s'(u)=S'(b+Lu,y)/L$, and define
\begin{equation}
  \label{eq:slice-error}
 J_j(y)=\int_{u_j}^{u_{j+1}}\left|s'(u)+\frac{H(b+Lu,y)}{\lambda L}-B_j(u)\right|^2\,du.
\end{equation}
This quantity measures the deviation from the best fit after accounting for the linear part of the transverse perturbation.

\begin{lemma}[Loss bound]
\label{thm:loss-bound}
For sufficiently small $d_0$ and $\norm{g-G}_\infty$, and then for $\lambda>0$ sufficiently
small depending on the fixed $\ell$ and $g$, the loss $E(N)=\tfrac12\norm{N-f}_2^2$ satisfies
throughout \eqref{eq:parameter-box}
\begin{equation}
  \label{eq:loss-bound}
 \begin{aligned}
 2\bigl(E(N')-E(N_0)\bigr)&\ge c_3d_Y^2-C\lambda^2\ell^4 h^6\\
 &\quad+c_4\lambda^2\ell^3\left(
    h^3\sum_{j=1}^n\norm{e_{j+1}-e_j}_{L^2(dy)}^2
    +\sum_{j=1}^n\int J_j\,dy\right).
 \end{aligned}
\end{equation}
Consequently every point of the box with $E(N')\le E(N_0)$ satisfies
\begin{equation}
  \label{eq:sublevel-estimates}
  \begin{aligned}
    d_Y &\le C\lambda\ell^2 h^3,\\
    \sum_{j=1}^n\norm{e_{j+1}-e_j}_{L^2(dy)}^2 &\le C\ell h^3,\\
    \sum_{j=1}^n\int J_j\,dy &\le C\ell h^6.
  \end{aligned}
\end{equation}
\end{lemma}

\begin{proof}
The residual $G+\lambda W-f$ is orthogonal to $H$ by \eqref{eq:transverse-orthogonality}. It is also orthogonal to
$S'-S_0$ by \eqref{eq:graph-orthogonality}, since both fans vanish wherever $F\ne W$. Expanding the difference
of squares now gives
\begin{equation}
  \label{eq:loss-expansion}
 \begin{aligned}
 2\bigl(E(N')-E(N_0)\bigr)&=\norm{H+\lambda(S'-W)}_2^2-\lambda^2\norm{S_0-W}_2^2\\
 &\quad+2\langle R,G+H+\lambda S'-f\rangle+\norm{R}_2^2.
 \end{aligned}
\end{equation}
As $nh<1$ and $1-T'_j\le L$, \eqref{eq:parameter-box} gives $\norm{S'}_\infty\le C\ell$. Hence the absolute value of the cross term on the second line is at most
\[
 Cd_Y^2\bigl(\norm{G-g}_\infty+C d_0+C\lambda\ell+\norm{f-g}_\infty\bigr)\le\tfrac12 c_2 d_Y^2.
\]
The inequality holds first by taking $d_0$ and the approximation error of $g$ small, then by
taking $\lambda$ small for fixed $\ell$. These choices use \eqref{eq:transverse-error} and are uniform in
$n$.

On $x<T'_1$ the first square in \eqref{eq:loss-expansion} contributes, for each $y$,
\[
 \int_0^{T'_1}H^2\,dx+\lambda^2 L^3 u_1^5/5-2\lambda\int_b^{T'_1}HW\,dx.
\]
The first integral includes the slab $x<1/2$. The last term has absolute value at most
$C\lambda\ell^2 h^3d_Y$, because $\int_b^{T'_1}W\,dx=L^2u_1^3/3$. This term accounts for the
error between the onset of the quadratic and the first active hinge.

On the $j$th active interval the expression inside the absolute value in \eqref{eq:slice-error} is
affine in $u$. Orthogonality in \eqref{eq:affine-fit} gives the exact contribution $\lambda^2
L^3(w_j^5/180+J_j)$ to the first square on that slice. Subtracting the reference error leaves
$\lambda^2 L^3(\Phi(u_1,\ldots,u_n)-\Phi(t)+\sum_j J_j)$ in addition to the slab and cross
terms. Integrate in $y$, apply \eqref{eq:mesh-coercivity} and \eqref{eq:transverse-error}, and use
\[
 C\lambda\ell^2 h^3 d_Y\le\tfrac14 c_2d_Y^2+C'\lambda^2\ell^4h^6.
\]
This proves \eqref{eq:loss-bound}. Comparing each nonnegative term to the error term proves
\eqref{eq:sublevel-estimates}. Keeping also the $e_1^2$ term of \eqref{eq:mesh-coercivity} in the same estimate gives
\begin{equation}
  \label{eq:first-displacement}
 \norm{e_1}_\infty^2\le C\norm{e_1}_{L^2(dy)}^2\le C\ell h^3,
\end{equation}
where the first inequality uses norm equivalence on the fixed space $\{Q/(1+\beta y_1):Q\in P_1\}$.
\end{proof}

\subsection{Interior parameters and negative traces}
\outlineat{2}{\thesubsection. Interior parameters and negative traces}
\label{sec:interior}
We now convert the integrated bounds of Lemma~\ref{thm:loss-bound} into pointwise margins for
competitors in \eqref{eq:parameter-box} with $E(N')\le E(N_0)$. None can lie on the boundary of the box,
for any $n\ge1$. Combining those margins with the graph trace identity \eqref{eq:trace-identity} and the
strict transverse margin from Proposition~\ref{thm:transverse-moments} yields strictly negative face forms on
every fan and transverse plane, establishing an unconstrained interior parent minimum for each
$k=n+3\ge4$.

\begin{proposition}[Interior sublevel set and face signs]
\label{thm:interior}
For a single choice of parameters in \eqref{eq:target}, simultaneously for all $n\ge1$, the entire
sublevel set $E(N')\le E(N_0)$ in \eqref{eq:parameter-box} lies in the interior of that box. At each such
point the residual $r=N'-f$ has strictly negative quadratic trace on every plane. More
precisely, for every $q\in P_1$ and $1\le j\le n$,
\begin{equation}
  \label{eq:negative-trace}
 \int r(T'_j(y),y)q(y)^2\,dy\le-c_5\lambda\ell h^2\norm{q}_{L^2(dy)}^2,
\end{equation}
and $r$ is pointwise strictly negative on each transverse plane inside the box. In particular,
the loss has an unconstrained local minimum with $k=n+3$ positive units on pairwise nonparallel
planes and with the estimates \eqref{eq:sublevel-estimates}.
\end{proposition}

\begin{proof}
All norms in the estimates on functions of $y$ below use $dy$. By telescoping from $e_{n+1}=0$ and applying Cauchy--Schwarz,
\[
 \norm{e_j}_2\le\sqrt n\left(\sum_{a=1}^n\norm{e_{a+1}-e_a}_2^2\right)^{1/2}\le C\sqrt\ell\,h.
\]
Each $e_j$ belongs to the same fixed space as $e_1$, so the bound holds in the supremum norm as
well. Thus $\norm{T'_j-T_j}_\infty\le C\ell^{3/2} h<\tau\ell h$ for sufficiently small $\ell$.

For an affine function of slope $v$ on an interval of length $w$, the integral of its square is
at least $w^3v^2/12$ by centering at the midpoint. Applying this to \eqref{eq:slice-error} and using
\eqref{eq:sublevel-estimates} yields
\[
 \norm*{\sum_{a\le j} A'_a+\frac{\partial_x H}{\lambda}-(u_j+u_{j+1})}_2
 \le C\sqrt\ell\,h^{3/2}.
\]
Since $\norm{\partial_x H/\lambda}_\infty\le C\ell^2h^3$ and the reference sum is
$t_j+t_{j+1}$, it follows that $|\sum_{a\le j}(A'_a-A_a)|\le C\sqrt\ell\,h$. Differencing
consecutive sums gives $|A'_j-A_j|<h/4$ when $\ell$ is small. The bound for $d_Y$ in
\eqref{eq:sublevel-estimates} gives $d_Y<d_0$ as well.

To control the trace on the $j$th graph, evaluate the affine error on the interval immediately to its right at the left endpoint,
\[
 D_j^*(y)=s'(u_j)+\frac{H(T'_j(y),y)}{\lambda L}-B_j(u_j).
\]
For an affine function $a$ on $[0,w]$, $|a(0)|^2\le(4/w)\int_0^w a(v)^2\,dv$. Indeed, in the
orthonormal basis consisting of the normalized constant and centered linear function, the
squared endpoint values are $1/w$ and $3/w$. Consequently \eqref{eq:sublevel-estimates} gives
\[
 \norm{D_j^*}_2^2\le C h^{-1}\int J_j\,dy\le C\ell h^5.
\]
By \eqref{eq:trace-identity} we can replace $f$ by $G+\lambda F$ in the trace integral. Since $B_j(u_j)-u_j^2=-w_j^2/6$, this yields
\[
 \int r(T'_j(y),y)q^2\,dy=\int\left[\lambda L\left(-\frac{w_j^2}6+D_j^*\right)
 +R(T'_j(y),y)\right]q^2\,dy.
\]
The negative term is at most $-\lambda\ell(1-2\tau)^2h^2\norm{q}_2^2/6$. For the other terms,
$\norm{q}_4^2\le C\norm{q}_2^2$ on $P_1$ and $\norm{R}_\infty\le C\lambda\ell^2h^3$. Their
combined absolute contribution is bounded by
\[
 C\lambda\ell h^2\bigl(\sqrt{\ell h}+\ell h\bigr)\norm{q}_2^2.
\]
This proves \eqref{eq:negative-trace} for small $\ell$ uniformly in $j,n$.

Finally, $g-G$ has a strictly positive minimum on the union of the three original transverse
line segments. By compactness there is $\delta>0$ for which $g-G\ge\delta$ whenever
$\min_i|l_i(y)|\le\delta$ in the square. On $l_i+q_i=0$ we have $|l_i|\le C d_Y$, and
throughout the box
\[
 \norm{N'-G}_\infty\le C(d_Y+\lambda\ell),\qquad \norm{f-g}_\infty\le C_\ell\lambda.
\]
On this sublevel set $d_Y\le C\lambda\ell^2 h^3$ by \eqref{eq:sublevel-estimates}. Thus $r\le-\delta/2$ on
every perturbed transverse plane for all sufficiently small $\lambda$. A nonzero affine
variation of a normalized graph restricts to a nonzero affine function on its two-dimensional
base. As each plane crosses the interior, the integral of $r$ times its square against the
positive surface measure is strictly negative.

To summarize the order of choice, the fixed lines give the constants in \eqref{eq:transverse-error}. Choose
$d_0$ and the tolerance for $g$ first, then fix $g$, $\beta$ and $\tau$. Choose $\ell$ small
enough for the interior and fan trace estimates, construct $p,p_0,p_1$, and finally take
$\lambda>0$ sufficiently small. All conclusions hold for every smaller positive $\lambda$ as
well. None of these choices depends on $n$.

Continuity gives a minimizer on the compact set \eqref{eq:parameter-box}, and its loss is at most
$E(N_0)$. The strict inequalities proved above make it an interior minimizer. For transverse
units one can absorb the positive output coefficient into the affine form. For fan units one
can divide the affine form by its positive $x$ coefficient and absorb that coefficient into the
output weight. Both operations are smooth locally and recover the original parameters upon
retaining a free positive scale per unit. The interior minimizer therefore gives a local
minimum in the original parameter space.
\end{proof}

\section{Positive curvature as the mesh shrinks}
\outlineat{1}{\thesection. Positive curvature as the mesh shrinks}
\label{sec:curvature}
Proposition~\ref{thm:interior} yields an interior minimizer with negative face forms, so the parent
Hessian is positive semidefinite, but Appendix~\ref{sec:attraction} requires strict positive definiteness
for every fan size $n\ge1$ at one fixed target. A naive perturbation bound in Euclidean
operator norm would have to beat a vanishing spectral gap, and at the reference values the
negative face terms cancel the part of the volume curvature that would control a common slope
in adjacent intervals. Instead we measure a fan output variation by its mean on each interval
and by \emph{differences} of successive slopes, in which the reference form is uniformly
coercive. The remaining difficulty is to control perturbation terms that are linear in the
relative mesh errors and quadratic in the slopes themselves: one coefficient cancels exactly,
another yields to summation by parts, and an interval-average stationarity identity controls
the last one, after which the transverse and mixed blocks close the estimate.

\begin{proposition}[Positive curvature of the parent]
\label{thm:curvature}
With the three transverse lines fixed, choose $d_0$ and the tolerance $\varepsilon_0$ for
$\norm{g-G}_\infty$ sufficiently small for Lemma~\ref{thm:loss-bound} and the transverse block
estimate below. Fix $g,\beta,\tau$ as in Proposition~\ref{thm:interior}. For sufficiently
small fixed $\ell>0$ and then sufficiently small fixed $\lambda>0$, the loss Hessian in the
graph and transverse coordinates $(q_i,A'_j,T'_j)$ is positive definite at every stationary
point in \eqref{eq:parameter-box} with $E(N')\le E(N_0)$, for all $n\ge1$. Here stationarity refers to
the unrestricted loss.
\end{proposition}

\begin{proof}
Write $Z=L/\ell$, and use the notation $[v]=\int Z^3 v\,dy$. All constants below can be taken
independent of $n,\ell,\lambda$ in the indicated order of choice, with $\lambda\le1$. Recall
that $G'-G=H+R$ and $H=\sum_i I_i q_i$. There is a set $B\subset[0,1]^2$ such that
\begin{equation}
  \label{eq:residual-support}
 |B|\le Cd_Y,\qquad |R(x,y)|\le Cd_Y\ind_B(y)\quad\text{for every } x.
\end{equation}
Indeed one can take the union of the three strips $|l_i(y)|\le Cd_Y$. Outside these strips each
perturbed transverse unit has its original activity throughout the slice.

\paragraph{Relative errors and a stationarity identity.}
We measure width error in units of $h$, slope error in units of $h$ and mean error in units of
$h^2$. These are the sizes of one mesh interval, a typical slope increment and the endpoint
error of an affine fit, respectively. Set $U_j=(u_j+u_{j+1})/2$, $C_j=\sum_{a\le j} A'_a$ and
let $B_j$ be the affine fit from \eqref{eq:affine-fit} on $[u_j,u_{j+1}]$. Define $s_j,d_j,m_j$ by
\[
 \begin{aligned}
 &a_j=w_j/h=1+s_j,\qquad d_j=(C_j+H_x/\lambda-2U_j)/h,\\
 &\frac{S'(b+Lu,y)}{L}+\frac{H(b+Lu,y)}{\lambda L}-B_j(u)
 =h^2m_j+hd_j(u-U_j),\qquad u_j\le u\le u_{j+1}.
 \end{aligned}
\]
Here $H_x$ depends only on $y$. On each original transverse cell the three relative errors
belong to the fixed space $P_2/Z^2$. Indeed $u_j\in P_1/Z$, the active expression for $S'/L$
has constant slope and intercept in $P_1/Z$, and $B_j(U_j)=U_j^2+w_j^2/12$. The expression for
$H/L$ on each cell has the same affine structure. With essential suprema, put
$\epsilon_j=\norm{s_j}_\infty+\norm{d_j}_\infty+\norm{m_j}_\infty$. Since $w_j\asymp h$, the identity
$J_j=h^4 w_jm_j^2+h^2w_j^3d_j^2/12$ and \eqref{eq:sublevel-estimates} give
\[
 \sum_j\int_Y(m_j^2+d_j^2)\,dy\le Ch^{-5}\sum_j\int_Y J_j\,dy\le C\ell h .
\]
The width term in \eqref{eq:sublevel-estimates} gives the same bound for
$\sum_j\int_Y s_j^2\,dy$. Norm equivalence on the fixed transverse
cells now yields
\begin{equation}
  \label{eq:error-budget}
 \sum_{j=1}^n\epsilon_j^2\le C\ell h,\qquad d_Y\le C\lambda\ell^2h^3.
\end{equation}

In derivatives involving only fan parameters we may use $r_0=H+R+\lambda(S'-F)$ in place of
$N'-f$ by \eqref{eq:graph-orthogonality} and its first two derivatives. In particular the trace substitution is
an identity after integration. A variation equal to $\delta S'/L=1$ on the $j$th interval and
zero elsewhere, up to null sets, is realized by taking $\delta T'_j=-L/A'_j$ and $\delta
T'_{j+1}=L/A'_{j+1}$, omitting the second term for $j=n$. Both variations are affine in $y$.
Stationarity in this direction gives $\int r_0\,\delta S'\,dx\,dy=0$. Substitute $dx=L\,du$, use the
zero mean of $B_j-u^2$ and divide by $\lambda\ell^3h^3$. We obtain
\begin{equation}
  \label{eq:signed-mean}
 \begin{aligned}
 {}[a_jm_j]&=-\left[\int_{u_j}^{u_{j+1}}\frac{R(b+Lu,y)}{\lambda Lh^3}\,du\right],\\
 \bigl|[a_jm_j]\bigr|
 &\le C\frac{d_Y^2}{\lambda\ell h^2}\le C\lambda\ell^3 h^4.
 \end{aligned}
\end{equation}
The factor $d_Y^2$ uses both the height and the projected area in \eqref{eq:residual-support}. The gain over
the individual estimates on $m_j$ will matter when we sum a term containing $m_j$ times the
square of a slowly varying slope.

\paragraph{The fan quadratic form.}
For an arbitrary fan variation write, on the interior of interval $j$,
\[
 \delta S'/L=\pi_j(y)+\frac{\xi_j}{h}(u-U_j),\qquad
 \xi_j=h\,\delta C_j\in\mathbb R,\qquad \pi_j\in P_1/Z.
\]
The last inclusion follows by differentiating the active affine expression at fixed $u$ and
then evaluating at $U_j$. For $j\ge2$ write $\Delta v_j=v_j-v_{j-1}$ and $\bar
v_j=(v_j+v_{j-1})/2$, with bars on products denoting averages of the products. The jump $b_j^*$
of $\delta S'/L$ at $u_j$ equals $-A'_j\delta T'_j/L$, so
\[
 b_1^*=\pi_1-a_1\xi_1/2,\qquad
 b_j^*=\Delta\pi_j-\bar\xi_j-\overline{s\xi}_j\quad(j\ge2).
\]
Let $K_j=-r_0(T'_j,y)/(\lambda Lh A'_j)$. The fan Hessian evaluated on this variation and divided by $\lambda^2\ell^3 h$ is
\begin{equation}
  \label{eq:fan-hessian}
 Q=\left[\sum_{j=1}^n\left(a_j\pi_j^2+\frac{a_j^3}{12}\xi_j^2\right)
 -\sum_{j=1}^n K_j(b_j^*)^2\right].
\end{equation}
Indeed the integral of $\lambda^2(\delta S')^2$ gives the first sum, the mixed residual term in
$\delta A'_j\,\delta T'_j$ vanishes by graph stationarity, and the moving boundary contributes
$\lambda\int r_0(T'_j,y)A'_j(\delta T'_j)^2\,dy$.

For $j\ge2$, taking differences of slopes and averaging the two endpoint expressions for the residual gives
\[
 \begin{aligned}
 A'_j/h&=a_j+a_{j-1}+\Delta d_j,\\
 -\frac{(r_0-R)(T'_j,y)}{\lambda L h^2}
 &=\frac{a_j^2+a_{j-1}^2}{12}+\frac{\Delta(ad)_j}{4}-\bar m_j.
 \end{aligned}
\]
In the second equality the affine fit has residual $-w_i^2/6$ at both ends of interval $i$. Put
$E_j^*=\epsilon_j+\epsilon_{j-1}$ for $j\ge2$ and $R_j^*=-R(T'_j,y)/(\lambda Lh A'_j)$ for all
$j$. Expanding the quotient, whose denominator $A'_j/h$ is bounded away from zero by
\eqref{eq:parameter-box}, gives
\begin{equation}
  \label{eq:boundary-expansion}
 K_j=\frac1{12}+\frac{\bar s_j+\Delta d_j}{12}-\frac{\bar m_j}2+O((E_j^*)^2)+R_j^*\qquad(j\ge2).
\end{equation}
To check the remainder in \eqref{eq:boundary-expansion}, write $t=2\bar s_j+\Delta d_j$ and
$u=(\bar s_j+\Delta d_j)/12-\bar m_j/2$. Multiplication by
$A'_j/h=2+t$ gives the exact remainder
\[
 K_j-R_j^*-\tfrac1{12}-u=
 \frac{(s_j^2+s_{j-1}^2)/12+\Delta(sd)_j/4-tu}{2+t}.
\]
By \eqref{eq:parameter-box} the denominator is at least $7/4$. This gives the stated
quadratic bound without a mesh-dependent constant.

At the first boundary we have
\[
 \frac{A'_1}h=\frac{2u_1}h+a_1+d_1-\frac{H_x}{\lambda h},\qquad
 -\frac{(r_0-R)(T'_1,y)}{\lambda Lh^2}=\frac{a_1^2}6-m_1+\frac{a_1d_1}2.
\]
Thus $K_1=\kappa+O(\sqrt\ell)+R_1^*$ with $\kappa=1/(6(1+2c))$, using $\norm{e_1}_\infty\le
C\sqrt\ell h$ and $\norm{H_x}_\infty\le Cd_Y$. For all $j$, $[|R_j^*|]\le C\lambda\ell^3 h^4$
by \eqref{eq:residual-support} and \eqref{eq:error-budget}.

\paragraph{Coercivity of the reference form.}
The boundary terms in \eqref{eq:fan-hessian} are subtracted. At the reference values they cancel the
part of the volume term that would control a common slope in adjacent intervals. The remaining
squares control slope differences and both end values. Let $Q_0$ be \eqref{eq:fan-hessian} with the
same $\pi_j,\xi_j$, but all $s_j=0$, $K_1=\kappa$ and $K_j=1/12$ for $j\ge2$. Define
\[
 D=\xi_1^2+\xi_n^2+\sum_{j=2}^n(\Delta\xi_j)^2,\qquad
 P_*=\sum_{j=1}^n[\pi_j^2],\qquad\mathcal A=P_*+D.
\]
Assign half of each interval contribution to each end, and use
\[
 \sum_{j=2}^n\Delta\pi_j\,\bar\xi_j=\pi_n\xi_n-\pi_1\xi_1-\sum_{j=2}^n\bar\pi_j\,\Delta\xi_j.
\]
The expression inside the brackets defining $Q_0$ becomes
\begin{equation}
  \label{eq:reference-form}
 \begin{aligned}
 &\sum_{j=2}^n\left(\frac{(\Delta\pi_j)^2}{6}+\bar\pi_j^2-\frac{\bar\pi_j\Delta\xi_j}6+\frac{(\Delta\xi_j)^2}{48}\right)\\
 &\quad+\frac{\pi_1^2}2+\frac{\xi_1^2}{24}-\kappa(\pi_1-\xi_1/2)^2-\frac{\pi_1\xi_1}6\\
 &\quad+\frac{\pi_n^2}2+\frac{\xi_n^2}{24}+\frac{\pi_n\xi_n}6.
 \end{aligned}
\end{equation}
The two-variable blocks in $(\bar\pi_j,\Delta\xi_j)$ and in $(\pi_n,\xi_n)$ each have
determinant $1/72$. The block in $(\pi_1,\xi_1)$ has determinant $1/72-\kappa/12>0$ and
positive leading entry. To get a common constant in \eqref{eq:reference-form}, increase $\kappa$ to $1/10$ to decrease the left block. Table~\ref{tab:minors}
shows that the leading principal minors of each matrix after subtracting $I/100$ are positive.

\begin{table}[!htbp]
  \centering
  \caption{Leading principal minors after setting $\kappa=1/10$ and subtracting $I/100$.}
  \label{tab:minors}
  \begin{tabular}{@{}lccc@{}}
    \toprule
    Order & $(\bar\pi_j,\Delta\xi_j)$ & $(\pi_n,\xi_n)$ & $(\pi_1,\xi_1)$ \\
    \midrule
    $1$ & $99/100$ & $49/100$ & $39/100$ \\
    $2$ & $1361/360000$ & $1543/180000$ & $67/45000$ \\
    \bottomrule
  \end{tabular}
\end{table}

Since $\bar\pi_j^2+(\Delta\pi_j)^2/4=(\pi_{j-1}^2+\pi_j^2)/2$,
the separate term $(\Delta\pi_j)^2/6$ more than covers the missing part
of the average with coefficient $1/100$. Each endpoint supplies at least
half its $\pi^2$ share, also when $n=1$ and the endpoints coincide.
Integration using $[1]\ge1$ gives $Q_0\ge (P_*+D)/100=\mathcal A/100$.

We will use
\begin{equation}
  \label{eq:discrete-estimates}
 \max_j|\xi_j|^2\le CD/h,\qquad \sum_j\xi_j^2\le CD/h^2,\qquad
 \sum_j\norm{\pi_j}_\infty^2\le CP_*.
\end{equation}
The first two estimates follow by summing differences from the first endpoint and using $n<h^{-1}$. The last uses the fixed space $P_1/Z$.

\paragraph{Control of the perturbation.}
We prove $|Q-Q_0|\le C\sqrt\ell\,\mathcal A$. All $R_j^*$ terms together cost at most
$C\lambda\ell^3 h^4(P_*+D/h^2)$ by \eqref{eq:discrete-estimates}. The remaining first-boundary perturbation
costs at most $C\sqrt\ell\,\mathcal A$. From \eqref{eq:error-budget} and \eqref{eq:discrete-estimates},
\begin{equation}
  \label{eq:weighted-errors}
 \sum_{j=2}^n(E_j^*)^2(|\xi_j|+|\xi_{j-1}|)^2+\sum_{j=1}^n\epsilon_j^2\xi_j^2\le C\ell D.
\end{equation}
Consequently all terms of order at least two in the relative errors in \eqref{eq:fan-hessian} and
\eqref{eq:boundary-expansion} together cost at most $C\ell\mathcal A$. Indeed on an interior edge they are
bounded by $C(E_j^*)^2$ times the sum of the four adjacent squares of $\pi,\xi$, and the
interval terms have the corresponding one-index bound. All first-order terms containing $\pi$
cost at most $C\sqrt\ell\,\mathcal A$ by Cauchy--Schwarz and \eqref{eq:weighted-errors}. The remaining
linear terms inside the brackets are
\begin{equation}
  \label{eq:linear-terms}
 \frac14\sum_{j=1}^n s_j\xi_j^2-\sum_{j=2}^n\left(
 \frac{\bar s_j+\Delta d_j}{12}\bar\xi_j^2-\frac{\bar m_j}2\bar\xi_j^2
 +\frac{\bar\xi_j\overline{s\xi}_j}{6}\right).
\end{equation}

For the $s$ terms, share each interval contribution equally between its endpoints. At every interior edge use
\[
  \begin{aligned}
    \overline{s\xi}_j &= \bar s_j\bar\xi_j+\Delta s_j\Delta\xi_j/4,\\
    \overline{s\xi^2}_j &= \bar s_j\bar\xi_j^2+\bar s_j(\Delta\xi_j)^2/4
                         +\Delta s_j\bar\xi_j\Delta\xi_j/2.
  \end{aligned}
\]
The coefficient of $\bar s_j\bar\xi_j^2$ is $1/4-1/12-1/6=0$. Combining the $s$ and $d$ terms in \eqref{eq:linear-terms} and telescoping $\Delta(d\xi^2)_j$ gives
\[
 \begin{aligned}
 &\frac{s_1\xi_1^2+s_n\xi_n^2}{8}+\frac{d_1\xi_1^2-d_n\xi_n^2}{12}\\
 &\quad+\sum_{j=2}^n\biggl\{\left(\frac{\bar s_j}{16}+\frac{\Delta d_j}{48}\right)(\Delta\xi_j)^2
 +\left(\frac{\Delta s_j}{12}+\frac{\bar d_j}6\right)\bar\xi_j\Delta\xi_j\biggr\}.
 \end{aligned}
\]
The endpoint and squared-difference terms cost at most $C(\max_j\epsilon_j)D$. By
Cauchy--Schwarz and \eqref{eq:weighted-errors}, the remaining sum costs at most $C(\ell D)^{1/2}D^{1/2}$.
Both bounds are $O(\sqrt\ell D)$. For the remaining term in \eqref{eq:linear-terms}, use
$[m_j]=[a_jm_j]-[s_jm_j]$. Equation~\eqref{eq:signed-mean} gives
$|[m_j]|\le C(\epsilon_j^2+\lambda\ell^3h^4)$.
Each mean enters the edge sum with total weight at most one.
Since $\xi_j$ is independent of $y$, \eqref{eq:error-budget} and \eqref{eq:discrete-estimates} yield
\[
 \frac12\left|\sum_{j=2}^n [\bar m_j]\bar\xi_j^2\right|
 \le \tfrac12\max_j\xi_j^2\sum_j|[m_j]|
 \le C\frac{D}{h}(\ell h+\lambda\ell^3h^3).
\]
For $n=1$ the sum is empty. Taking absolute values before integrating
the signed means would lose this estimate.
This proves $|Q-Q_0|\le C_1\sqrt\ell\,\mathcal A$ and hence
$Q\ge(1/100-C_1\sqrt\ell)\mathcal A$.

If $\mathcal A=0$, all $\xi_j$ vanish and thus all $\delta A'_j$ vanish. All $\pi_j$ also
vanish, so each jump $b_j^*$ is zero, forcing every $\delta T'_j$ to vanish.

The signed estimate is essential. To test what follows from
\eqref{eq:error-budget} alone, consider arrays without imposing stationarity.
For $4\mid n$ set $s_j=d_j=\pi_j=0$, $m_j=\sqrt\ell/(n+1)$ and
$\xi_j=\min(j,n+1-j)/(n+1)$. These arrays satisfy the squared error
budget and $\mathcal A=D\le1/(n+1)$. At least $n/4$ interior edges have
$\bar\xi_j\ge1/5$, so $\sum_{j=2}^n[\bar m_j]\bar\xi_j^2\ge\sqrt\ell/125$.
The ratio to $\sqrt\ell\,\mathcal A$ grows without bound. These arrays violate the bound in \eqref{eq:signed-mean} for large $n$.

\paragraph{Transverse and mixed variations.}
Let $v$ be the Euclidean norm of the coefficient variations $\delta q_i$, and put
\[
 V=\sum_i\ind_{\{l_i+q_i>0\}}\delta q_i,\qquad V_0=\sum_i I_i\delta q_i.
\]
Then $|V-V_0|\le Cv\ind_B$ and $|V_0|+|\partial_xV_0|\le Cv$. By \eqref{eq:transverse-error} the integral of
$V_0^2$ over $x<1/2$ is at least $c_2 v^2$. Replacing $V_0$ by $V$ changes this integral by at
most $C d_Y v^2$. The transverse Hessian equals $\int V^2$ plus the sum of residual traces of
$(\delta q_i)^2$ on the perturbed transverse planes, with the reciprocal gradient factors.
Their total absolute value is at most $C\norm{N'-f}_\infty v^2$, since a fixed coordinate
derivative of each affine form stays bounded away from zero and the base of its graph has
bounded area. As $\norm{N'-f}_\infty\le\norm{G-g}_\infty+C(d_Y+\lambda\ell)+C_\ell\lambda$, we
ensure a lower bound $c_3 v^2$ for this block by choosing the initial tolerance for $g$
sufficiently small and then $\lambda$ sufficiently small after $\ell$ is fixed. The constants
governing that tolerance use only the original transverse planes.

The mixed Hessian entry is $\lambda\int V\,\delta S'\,dx\,dy$. On each slice $V_0$ is affine in
$x$. The slope component of $\delta S'/L$ has zero mean on the interval, so only the linear
part of $V_0$ about the midpoint contributes to its pairing. In fact
\[
 \int_{T'_j}^{T'_{j+1}} V_0\,\delta S'\,dx=L^2w_j V_0(b+LU_j,y)\pi_j+
 \frac{L^3 w_j^3}{12h}(\partial_xV_0)\xi_j,\qquad T'_{n+1}=1.
\]
Using \eqref{eq:discrete-estimates} and Cauchy--Schwarz gives $\sum_j\norm{\pi_j}_\infty\le Ch^{-1/2}\sqrt{P_*}$ and $\sum_j|\xi_j|\le Ch^{-3/2}\sqrt D$. Hence
\[
 \begin{aligned}
 \left|\lambda\int V_0\,\delta S'\,dx\,dy\right|
 &\le C\lambda v\left(\ell^2h\sum_j\norm{\pi_j}_\infty+\ell^3h^2\sum_j|\xi_j|\right) \\
 &\le C\lambda v\ell^2\sqrt{h\mathcal A},\\
 \left|\lambda\int(V-V_0)\,\delta S'\,dx\,dy\right|
 &\le C\lambda v d_Y\ell^2h\sum_j(\norm{\pi_j}_\infty+|\xi_j|) \\
 &\le C\lambda v\ell^2\sqrt{h\mathcal A}\,(d_Y/h).
 \end{aligned}
\]
By \eqref{eq:error-budget}, $d_Y/h\le C\lambda\ell^2 h^2$. Thus the mixed entry is bounded by
$C\sqrt\ell\,v(\lambda\ell^{3/2}\sqrt{h\mathcal A})$. Set $U^2=\lambda^2\ell^3h\mathcal A$ and let $C_2$ be the mixed
bound constant. Combining the three estimates, the full Hessian is at least
\[
 \begin{aligned}
   c_3v^2+(1/100-C_1\sqrt\ell)U^2-2C_2\sqrt\ell\,vU
     &\ge c_3v^2/2+U^2/400\\
     &\ge c_4(v^2+\lambda^2\ell^3 h\mathcal A)
 \end{aligned}
\]
provided $C_1\sqrt\ell\le1/200$ and $2C_2^2\ell/c_3\le1/400$.
The constants depend only on the fixed transverse cells and the margins in
\eqref{eq:parameter-box}. Thus the same choice of $\ell$ before $\lambda$ works
for every $n$, proving positive definiteness.
\end{proof}

\section{The smallest eigenvalue before splitting}
\outlineat{1}{\thesection. The smallest eigenvalue before splitting}
\label{sec:eigenvalue}
Appendix~\ref{sec:curvature} proves positive definiteness of the parent Hessian in a mesh-adapted norm,
but a change of coordinates whose Jacobian depends on width can alter eigenvalue orders even
while preserving positive definiteness at a stationary point. To bridge from that coercivity
estimate to the $5m$-parameter spectral analysis after splitting in Appendix~\ref{sec:conditioning}, we
first determine the exact smallest-eigenvalue order in absorbed parent coordinates. Write each
positive unit as $(V)_+$ and give the affine form $V$ the Euclidean norm $|V|_{\mathrm{aff}}$
of its four coefficients, including the constant. Use the sum of squared coefficient norms for
the squared norm of a network variation.

\begin{corollary}[Smallest eigenvalue in absorbed coordinates]
\label{thm:eigenvalue}
At any stationary point in Proposition~\ref{thm:curvature}, let $\mathcal H$ be the loss Hessian in these $4k$ coordinates. Then
\[
 \lambda_{\min}(\mathcal H)\asymp\ell^3 h^3.
\]
The comparison constants are independent of $n,\ell,\lambda$ in the order of choice
of that proposition. In particular, for the fixed target the smallest eigenvalue is of order
$k^{-3}$ for $k=n+3\ge4$. For the three smaller values of $k$ the same order, with constants
allowed to depend on the fixed target, holds at the chosen corner minima.
\end{corollary}

\begin{proof}
Write $v$ for the norm of the transverse coefficient variation. The fan forms are $V_j=\lambda
A'_j(x-T'_j)$. Since the change of variables is smooth and invertible locally, at a stationary
point the two Hessian quadratic forms agree on corresponding variations. The lower bound in the
proof of Proposition~\ref{thm:curvature} is
\[
 \mathcal H[\delta,\delta]\ge c_*\bigl(v^2+\lambda^2\ell^3 h\mathcal A\bigr).
\]
Put $\xi_0=0$. By the definitions of $\xi_j$ and $b_j^*$,
\[
 \delta V_j=\lambda\left(\frac{\xi_j-\xi_{j-1}}h(x-T'_j)+Lb_j^*\right).
\]
The forms $x-T'_j$ have uniformly bounded coefficients, and $Lb_j^*$ is affine with coefficient
norm at most $C\ell\norm{b_j^*}_\infty$. By the jump formulas and \eqref{eq:discrete-estimates},
\[
 \sum_{j=1}^n\norm{b_j^*}_\infty^2\le C(P_*+D/h^2),\qquad
 \sum_{j=1}^n|\delta V_j|_{\mathrm{aff}}^2\le C\lambda^2 h^{-2}\mathcal A.
\]
This gives the lower bound in the stated norm.

For the upper bound vary only the last form by $\delta V_n=x-T'_n$. This variation has
coefficient norm at least one. It changes only the amplitude, so the second derivative of the
loss in this direction is exactly
\[
 \norm{(x-T'_n)_+}_2^2=\tfrac13\int(1-T'_n)^3\,dy=\tfrac13\int L^3w_n^3\,dy\le C\ell^3 h^3.
\]
This bounds the Rayleigh quotient from above. For $1\le k\le3$, Proposition~\ref{thm:transverse-moments} and
continuation to the fixed target give positive definite Hessians at finitely many chosen corner
minima in the same absorbed coordinates. Their bounds can be included by adjusting the
constants. The fixed affine change back to the original input box preserves both estimates up
to constant factors.
\end{proof}

\section{One choice of target and a common risk gap}
\outlineat{1}{\thesection. One choice of target and a common risk gap}
\label{sec:risk-gap}
We now assemble the parent sequence and complete the proofs of Theorems~\ref{thm:attraction} and
\ref{thm:components}. Fix a minimum in effective coordinates as constructed above: for $k\le3$ use a
sum of $k$ corner units continued to the target \eqref{eq:target}, and for $k\ge4$ use an interior
minimizer from Proposition~\ref{thm:interior}. Denote the resulting function by $N_k$. Its effective
Hessian is positive definite by Proposition~\ref{thm:transverse-moments} or the curvature estimate of
Appendix~\ref{sec:curvature}, and all its face forms are negative definite. Below we first secure a
uniform risk gap $\delta>0$ using explicit low-width competitors, and then record the
non-circular order of parameter choices fixing one target $f$ independently of $k$ and $m$,
leaving only the $5m$-parameter conditioning bounds and uniform step threshold to
Appendix~\ref{sec:conditioning}.

\subsection{The loss gap}
\outlineat{2}{\thesubsection. The loss gap}
\label{sec:loss-gap}
We can choose the constants so that these minima stay uniformly above the risk attainable at
the same width. First set $\lambda=0$. For $k\le3$ the corner networks tend uniformly to zero
as
$\varepsilon_0\to0$, while $g$ tends to $G$. For target $G$, using $(l_1)_+$ in place
of zero improves the risk by at least $\norm{(l_1)_+}_2^2/2$ because the other two hinges are
nonnegative. Choose $\varepsilon_0$ small enough to retain a positive margin. Continuation to
small $\lambda>0$ preserves half this margin.

For the other widths, keep this choice of $g$ and take one corner unit $U_v$ obtained at
$\lambda=0$. Varying its amplitude gives $\langle g,U_v\rangle=\norm{U_v}_2^2$. Its support is
disjoint from the active region of $G$, so the four-unit network $G+U_v$ improves on $G$ by
$\norm{U_v}_2^2/2$ for that target. For $\lambda>0$ and $k\ge4$, the box constraints and
\eqref{eq:sublevel-estimates} give
\[
 \norm{N_k-G}_\infty\le Cd_Y+C\lambda\ell,\qquad
 \norm{f-g}_\infty=O_\ell(\lambda).
\]
Thus decreasing $\lambda$ once preserves at least half this second improvement, simultaneously
for all $k\ge4$. Each competitor fits at every width for which we use it. This fixes the
positive constant $\delta$ in Theorem~\ref{thm:attraction}.

\subsection{Completing the proofs}
\outlineat{2}{\thesubsection. Completing the proofs}
\label{sec:main-proofs}
The choices can now be read in order. First take $d_0$ and $\varepsilon_0$ small enough for the
transverse estimates and the comparison for $k\le3$. In Proposition~\ref{thm:transverse-moments} choose the
smoothing scale and polynomial accuracy also to satisfy Lemma~\ref{thm:corner-test}. Fix $g$, then
$\beta$ and $\tau$, then $\ell$ small enough for Propositions~\ref{thm:interior} and \ref{thm:curvature}.
Construct $p,p_0,p_1$. Finally choose $\lambda>0$ small enough for strong convexity,
persistence of the corners, the test in \eqref{eq:corner-witness}, both fan propositions and the gap for
$k\ge4$. This fixes $f$ before any choice of width.

Every effective plane contains a relatively open patch away from the others where the gradient
jumps. A finite representation must cover that patch with its own break planes, hence must
contain the same plane. This gives the exact width assertion, also for almost-everywhere
equality by continuity. The slope bounds in \eqref{eq:parameter-box} give projective separation at least
$c/k$ and at most $C/k$ for adjacent fan planes. The transverse planes stay separated from each
other and the fan. The finitely many small widths are covered by adjusting the constants.

Appendix~\ref{sec:attraction} now applies to every one of these parents. It gives attraction with
arbitrary positive multiplicities, completing Theorem~\ref{thm:attraction} apart from the common step
threshold. The sign in \eqref{eq:corner-witness} verifies the extra hypothesis of Appendix~\ref{sec:components},
proving Theorem~\ref{thm:components} and Corollaries~\ref{thm:fixed-imbalances} and~\ref{cor:quotient}. The common step and the conditioning
assertion of Theorem~\ref{thm:conditioning} follow together in Appendix~\ref{sec:conditioning}.

The distinction between components and barriers is already visible with three units. To move
the extra copy from $P$ to $Q$, one can balance the factors, shrink the copy on $P$ to a zero
pair, and grow a negative copy on $Q$, adjusting the positive amplitudes on the two planes. The
intermediate zero pair permits a decrease in loss, as computed in Appendix~\ref{sec:paths}. That single failure of local minimality is
compatible with an entire path of stationary parameters at constant loss. The three boundary
tests of Appendix~\ref{sec:components} rule out every alternative route inside the set of minima.

\section{Conditioning and a common step size}
\outlineat{1}{\thesection. Conditioning and a common step size}
\label{sec:conditioning}
Fix the $k$ positive parent units chosen in Appendix~\ref{sec:risk-gap} and write them as $(V_j)_+$. We
consider only the signed splittings in Appendix~\ref{sec:attraction}. In group $j$ each input affine form
$U_{ji}$ is a positive multiple of $V_j$, exactly one output weight $a_{ji}$ is positive and
the others are negative, and $\sum_i a_{ji}U_{ji}=V_j$. We include singletons. We make no
assertion about other representations of $N_k$. Write $H$ for the loss Hessian in all $5m$
original parameters and $\lambda_{\min}^+(H)$ for its smallest positive eigenvalue.

The $k^4$ condition-number barrier arises from two opposing effects on the fan. Because affine
forms on $\mathbb R^3$ form a four-dimensional space, the normalized affine forms of any five
consecutive fan planes are linearly dependent, giving an amplitude variation whose output
vanishes outside a short strip of width $O(1/k)$ and produces small curvature. By contrast, a
collective amplitude motion across many fan planes adds coherently on a common active region
and produces a large response. Comparing these two tests yields the $k^4$ lower bound at
arbitrary positive scales and shares within this split family. To obtain the matching upper
bound---and a common step size for local gradient descent at suitable balanced
representatives---we must also control the induced parent variations through
Corollary~\ref{thm:eigenvalue} and the relative motions of the faces through the face forms, and
choose the scales on the fan planes to balance the top eigenvalue against the number of fan
planes.

\begin{proposition}[Spectral bounds and step size]
\label{thm:spectral-bounds}
Every such splitting, at every choice of its scales, satisfies
\[
 \frac{\lambda_{\max}(H)}{\lambda_{\min}^+(H)}\ge c_f k^4.
\]

For each prescribed partition there are representatives attaining this order with either of the following pairs of spectral bounds.
\[
  \begin{alignedat}{3}
    &\text{First scaling}  &\qquad \lambda_{\max}(H)&\asymp k, &\qquad \lambda_{\min}^+(H)&\asymp k^{-3},\\
    &\text{Second scaling} &\qquad \lambda_{\max}(H)&\asymp 1, &\qquad \lambda_{\min}^+(H)&\asymp k^{-4}.
  \end{alignedat}
\]
All constants can depend on the fixed construction but are independent of $k,m$ and the
multiplicities. With the second choice, the conclusion about gradient descent in
Theorem~\ref{thm:attraction} holds for every $0<\eta\le\eta_0$ with a single $\eta_0>0$ independent of
all widths and partitions. The attracting open sets may depend on the partition and the width.
\end{proposition}

\begin{proof}
We first work on the unit cube with Euclidean coefficient norms, denoted by $|\cdot|$ for
affine forms. The input change acts by a direct sum of identical invertible blocks on the
parameters. It preserves norms and distances to the corresponding Hessian kernels up to fixed
factors. Indeed, for a positive semidefinite Hessian the smallest positive eigenvalue is the
infimum, off the kernel, of the quadratic form divided by squared distance to the kernel. Thus
both spectral estimates carry over to the original metric.

\paragraph{Five consecutive planes.}
For an arbitrary variation $v$ put
\[
 W_j(v)=\sum_i(a_{ji}\delta U_{ji}+U_{ji}\delta a_{ji}),\qquad
 E_j=V_j/|V_j|,\qquad S_j=\sum_i(a_{ji}^2+|U_{ji}|^2).
\]
Every vector in $\ker H$ has $W_j=0$ for all $j$ by Appendix~\ref{sec:attraction}. In group $j$ take the
variation $g_j$ given by $\delta a_{ji}=|U_{ji}|$, $\delta U_{ji}=a_{ji} E_j$ and zero in all
other groups. Then $\langle g_j,v\rangle=\langle E_j,W_j(v)\rangle$, so
$g_j\perp\ker H$. Also $\norm{g_j}^2=S_j$ and $W_j(g_j)=S_j E_j$. These variations
keep the planes fixed. The second derivatives of the amplitude products pair to zero with the
residual by parent stationarity. Hence
\[
 H\left[\sum_j b_j g_j,\sum_j b_jg_j\right]=
 \norm*{\sum_j b_j S_j(E_j)_+}_2^2.
\]

It suffices to prove the condition number bound for large $k$, since the ratio is always at
least one. Index the fan by $1,\ldots,n$, $n=k-3$. Take $I=[n/4,n/2]\cap\mathbb Z$ and
$S=\sum_{j\in I}S_j$. By \eqref{eq:reference-planes} and \eqref{eq:parameter-box}, on $x>1-\ell/4$ all $E_j$ for $j\in
I$ are bounded below by a fixed positive constant. Testing with $\sum_{j\in I}g_j$ gives
$\lambda_{\max}(H)\ge c_f S$.

Partition $I$ into consecutive blocks of five, discarding at most four indices at the end. One
block $B$ has $\sum_{j\in B} S_j\le CS/k$. The five affine forms $E_j$ in this block lie in a
four-dimensional space. Choose $\sum_{j\in B}c_j^2=1$ with $\sum_{j\in B}c_j E_j=0$. Then
\[
 v=\sum_{j\in B}\frac{c_j}{S_j}g_j\perp\ker H,\qquad
 \norm{v}^2=\sum_{j\in B}\frac{c_j^2}{S_j}\ge ck/S.
\]
The first variation $\sum_{j\in B}c_j(E_j)_+$ vanishes on both sides of the strip between the
first and last planes in $B$. On every slice the strip has length at most $C_f/k$ and each
hinge there has height at most $C_f/k$. Thus $H[v,v]\le C_f k^{-3}$ and $\lambda_{\min}^+(H)\le
C_f Sk^{-4}$. This proves the universal bound within the stated family.

\paragraph{Choosing the scales.}\label{par:scales}
For a singleton take $(\sigma_i,t_i)=(1,1)$. For a group of size $p+1>1$ take
$(\sigma_1,t_1)=(1,2)$ and $(\sigma_i,t_i)=(-1,1/p)$ for $i>1$, suppressing the group index.
Then $\sum_i\sigma_i t_i=1$ and $\sum_i t_i\le3$. Set
\[
 a_{ji}=\sigma_i\sqrt{t_i}\,d_j,\qquad U_{ji}=\sqrt{t_i}\,V_j/d_j.
\]
Use $d_j=1$ on the transverse and corner planes. On all fan planes use $d_j=d$ with $d=1$ for
the first choice and $d=k^{-1/2}$ for the second. In either case $|V_j|\le C_f d_j^2$, since
the fan forms are $\lambda A'_j(x-T'_j)$ with $A'_j\asymp h$.

Let $R_j$ restrict an affine form to $V_j=0$, in the three affine coefficients of two base
variables. Eliminate $x$ on the fan and a fixed transverse coordinate on each other plane. The
maps $R_j$ and the extensions $L_j$ ignoring the eliminated coordinate have uniformly bounded
norm and $R_jL_j=I$. For the residual $r=N_k-f$ define
\[
 P_j(q)=-\int_{\{V_j=0\}\cap[0,1]^3}r q^2\,\frac{d\mathcal H^2}{|\nabla V_j|}.
\]
On the fan $P_j(q)\asymp_f h|q|^2$. The lower bound follows from \eqref{eq:negative-trace} after division
by $\lambda A'_j$. For the upper bound, use the same trace identity and error estimates in the
proof of Proposition~\ref{thm:interior}. The leading term and the two error terms in $\int
r(T'_j,y)q^2\,dy$ are each bounded in absolute value by $C\lambda\ell h^2\norm{q}_2^2$. On the
other planes $P_j(q)\asymp_f |q|^2$ by the uniform strict sign and fixed interior patches on
the transverse planes, and by strict definiteness in the finitely many corner cases.

For a raw variation $v$ with group components $v_j$, put
\[
 Y_{ji}=d_j\delta U_{ji}+\sigma_i V_j\delta a_{ji}/d_j,\qquad
 W_j=\sum_i\sigma_i\sqrt{t_i}\,Y_{ji},\qquad
 z_{ji}=R_j(Y_{ji}-\sqrt{t_i}\,W_j).
\]
Here $W_j=W_j(v)$ is the induced parent variation. The vectors $z_{ji}$ record the
relative motion of the faces. Together these quantities will detect every direction outside the
kernel. The Hessian is
\[
 H[v,v]=\norm*{\sum_j\ind_{\{V_j>0\}}W_j}_2^2
 -\sum_{j,i}\sigma_i P_j(R_jY_{ji}).
\]
Indeed the variation of $|a_{ji}|U_{ji}$ is $\sqrt{t_i}Y_{ji}$, and the factor $t_i$ from its
squared trace cancels the scale of the normal to $t_i V_j$. The product terms disappear by
stationarity in the absorbed affine coordinates.

Since $|W_j|\le C_f d_j\norm{v_j}$ and $R_j Y_{ji}=d_jR_j\delta U_{ji}$, Cauchy--Schwarz bounds
the volume term by $C_f(\sum_j d_j^2)\norm{v}^2$ and the absolute face contribution by $C_f\norm{v}^2$. Thus $\lambda_{\max}(H)\le C_f k d^2$. The reverse bound for large $k$ follows from
$S\ge|I|d^2$ above.

\paragraph{Controlling relative motion.}\label{par:traces}
In each group $\sum_i\sigma_i\sqrt{t_i}z_{ji}=0$. Thus $z_{j1}=0$ in a singleton, and
$2P_j(z_{j1})\le\sum_{i>1}P_j(z_{ji})$ in a split group. Expanding the face terms and writing
$\mathcal H$ for the parent Hessian gives
\[
 \begin{aligned}
 H[v,v]&=\mathcal H[W,W]+\sum_j\left(\sum_{i>1}P_j(z_{ji})-P_j(z_{j1})\right)\\
 &\ge c_f\left(k^{-3}\sum_j|W_j|^2+k^{-1}\sum_{j,i}|z_{ji}|^2\right)
 \end{aligned}
\]
by Corollary~\ref{thm:eigenvalue} and the finite corner cases. To turn this bound into a spectral
estimate, we need a short representative modulo the kernel. Taking zero output variations and
input variations $(\sqrt{t_i}W_j+L_j z_{ji})/d_j$ preserves all $W_j,z_{ji}$. The difference
from $v$ is therefore in the kernel. The squared norm of this representative is at most
$Cd^{-2}(\sum_j|W_j|^2+\sum_{j,i}|z_{ji}|^2)$. Consequently $\lambda_{\min}^+(H)\ge c_f d^2
k^{-3}$. Together with the condition number bound and the upper bound for $\lambda_{\max}(H)$
this proves both pairs of estimates, including the finitely many small widths.

\paragraph{A common step size.}\label{par:tube}
Return to the original metric with the second choice of scales. By continuity and constant
kernel dimension, shrink the compact manifold patch in Appendix~\ref{sec:attraction} so that at every
point of it the normal eigenvalues lie in $[\mu,L]$, where $\mu=c_f k^{-4}$ and $L=C_f$. For
$p=\pi\theta$ and $u=\theta-p$, shrink the tube further so that $\norm{\nabla\mathcal
L(\theta)-H(p)u}\le\mu\norm{u}/2$. For every $0<\eta\le1/L$, since $u\perp\ker H(p)$,
\[
 \norm{\theta-\eta\nabla\mathcal L(\theta)-p}\le\norm{(I-\eta H(p))u}
 +\eta\mu\norm{u}/2\le(1-\eta\mu/2)\norm{u}.
\]

The step length is at most $2\eta L\norm{u}$, so the sum of the lengths is bounded by
$4L\norm{u_0}/\mu$ as long as the iterates remain in the tube. Starting sufficiently close over
a smaller patch prevents a first exit and gives geometric convergence to a single point as
before. On the same tube the gradient estimates give the flow bounds of Appendix~\ref{sec:convergence}
with $a=\mu/2$ and $B=2L$. Thus $4L\norm{u_0}/\mu$ bounds the length for the flow and for every
$0<\eta\le1/L$. Take one initial neighborhood using this bound and remove the finitely many
closed sets of parallel initial directions. The remaining open set is nonempty and works for
both dynamics. Only the upper step threshold is uniform here. The tube and the contraction
factor may depend on the width.
\end{proof}

\begin{remark}[Balanced parameters]
\label{thm:balance}
The second choice can also be made with $|a_{ji}|=|U_{ji}|$ in the original metric, including
the bias. In the displayed scale formulas take $d_j^2$ equal to the
original coefficient norm of $V_j$. We give the details because the
Hessian can have a large kernel, and the Euclidean metric affects the step
size.

\paragraph{Exact balance in the input coordinates.}
Return first to the original box. The change of affine coefficients is
a direct sum of a fixed invertible matrix and hence changes distances by
bounded factors. Write $d_j$ for the \hyperref[par:scales]{second choice of scales} in the proof of Proposition~\ref{thm:spectral-bounds}, so $d_j=k^{-1/2}$
on the fan and $d_j=1$ elsewhere. With the original coefficient norm define
\[
  \widehat d_j=\sqrt{\norm{V_j}},\qquad
  \widehat a_{ji}=\sigma_i\sqrt{t_i}\,\widehat d_j,\qquad
  \widehat U_{ji}=\frac{\sqrt{t_i}}{\widehat d_j}V_j .
\]
Then $|\widehat a_{ji}|=\norm{\widehat U_{ji}}$ including the bias.
For a fan form $\lambda A'_j(x-T'_j)$ the coefficient of $x$ gives the
lower bound $\lambda A'_j$, while the coefficients of $T'_j$ are bounded
and $A'_j\asymp h$. Thus $\norm{V_j}\asymp_f k^{-1}$. The transverse
forms lie close to fixed nonzero forms and the corner list is finite.
Consequently $r_j=\widehat d_j/d_j$ and $r_j^{-1}$ are uniformly bounded
in $m,k$ and the multiplicities.

\paragraph{The positive spectrum.}
Fix these ratios and let $S$ be the block map
$(a_{ji},U_{ji})\mapsto(r_j a_{ji},U_{ji}/r_j)$.
The norms of $S$ and $S^{-1}$ are bounded by a common $B_f$
independently of the number of blocks. Since $\mathcal L(S\theta)=\mathcal L(\theta)$,
the Hessians at the two representatives satisfy
\[
 \widehat H=S^{-\top}HS^{-1},\qquad
 \ker\widehat H=S\ker H,\qquad
 \widehat H[Sv,Sv]=H[v,v].
\]
For $K=\ker H$,
$B_f^{-1}\operatorname{dist}(v,K)\le
\operatorname{dist}(Sv,SK)\le B_f\operatorname{dist}(v,K)$.
Taking the infimum of the quadratic form divided by squared distance to
the kernel bounds $\lambda_{\min}^+(\widehat H)/\lambda_{\min}^+(H)$
between $B_f^{-2}$ and $B_f^2$. Taking the supremum with squared norm
in the denominator gives the same bounds for the largest eigenvalues.
The second scaling in Proposition~\ref{thm:spectral-bounds} therefore gives
$\lambda_{\max}(\widehat H)\asymp_f1$ and
$\lambda_{\min}^+(\widehat H)\asymp_f k^{-4}$.
The \hyperref[par:tube]{local tube argument} applies afresh at this balanced point.

\paragraph{Unequal shares.}
Allow any $t_i>0$ for $i>1$ subject to
$t_1=1+\sum_{i>1}t_i\le C_0$. Then $\sum_i t_i\le2C_0$. The constraint
$\sqrt{t_1}\,z_{j1}=\sum_{i>1}\sqrt{t_i}\,z_{ji}$ gives
\[
 t_1P_j(z_{j1})\le(t_1-1)\sum_{i>1}P_j(z_{ji}).
\]
Thus the \hyperref[par:traces]{difference of the traces in the Hessian bound} controls the sum over
\emph{all} copies with factor $1/(2t_1-1)$. The corresponding short representative costs at most $C_f d^{-2}\sum_j(2C_0|W_j|^2+\sum_i |z_{ji}|^2)$
in squared norm. The same spectral orders and step conclusion follow
with constants also depending on $C_0$.
\end{remark}

\paragraph{Order of choices.}
The two uses of uniformity in the argument are distinct.
The comparisons in Appendix~\ref{sec:loss-gap} give one risk gap for every width.
The upper spectral bound gives one step threshold for the selected
representatives. Neither comparison estimates basin probabilities.
Table~\ref{tab:choices} summarizes which choices depend on the width.

\begin{table}[!htbp]
  \centering
  \caption{Order of choices and dependence on the allocation.}
  \label{tab:choices}
  \begin{tabularx}{\linewidth}{@{}l>{\raggedright\arraybackslash}X@{}}
    \toprule
    \textbf{Choice} & \textbf{Dependence}\\
    \midrule
    Target and margins &
    Fix $g,\beta,\tau$, then $\ell$, the polynomial corrections and finally
    $\lambda$. No width enters these choices.\\
    \addlinespace
    Parent function $N_k$ &
    Choose $k$ and number the planes before choosing $m$ or the multiplicities.\\
    \addlinespace
    Local convergence &
    The tube and rate may depend on the allocation. A single tube for that
    allocation works for all $0<\eta\le\eta_0$.\\
    \bottomrule
  \end{tabularx}
\end{table}

\clearpage
\section{What the local attraction result leaves open}
\outlineat{1}{\thesection. What the local attraction result leaves open}
\label{sec:discussion}
Theorem~\ref{thm:attraction} concerns a population loss and an open set of
initial conditions. Two observations clarify the role of these hypotheses.

\subsection{Finite samples and relative motion}
\outlineat{2}{\thesubsection. Finite samples and relative motion}
\label{sec:finite}
Consider a split from Theorem~\ref{thm:attraction} with $m>k$. If no sample lies on a
break plane, the minimum absolute preactivation on the finite sample is
positive. Small perturbations preserve all activation patterns. In the
chart of Appendix~\ref{sec:signed-split} the copies in each group share an active set and
$l_T$ is affine in $T$, so their predictions depend only on $\sum_i B_i$
and $\sum_i B_iT_i$. Fix the shares and scales. Small shifts satisfying
$\sum_i B_i\delta T_i=0$ in each group preserve every sample prediction
exactly. This gives $3(m-k)$ flat directions beyond scales and share
redistributions, a concrete instance of the empirical flatness associated
with widening a ReLU network~\citep{semiFlat}. If the split is also an empirical stationary point,
these directions lie in the empirical Hessian kernel. Indeed, the two
sums can replace $(B_1,T_1)$ in each chart since $B_1>0$. The loss
depends only on these sums, and at stationarity the Hessian transforms
by congruence. For the population loss, \eqref{eq:split-form} gives strictly positive
curvature along every nonzero such relative motion.

\subsection{Output signs and access to a split}
\outlineat{2}{\thesubsection. Output signs and access to a split}
\label{sec:signs}
Suppose Euclidean gradient flow stays in a smooth region of the loss
for all time and every initial imbalance $z_i$ is positive. By the invariant in Appendix~\ref{sec:imbalances}, $a_i(t)^2=z_i+\norm{q_i(t)}^2\ge z_i$, so each output
weight keeps its sign. Convergence to any split in Theorem~\ref{thm:attraction} at a
prescribed effective width $k$ requires exactly $k$ positive initial
output weights. If these flow and imbalance assumptions hold almost surely
and the initial output signs are independent and equally likely, the
probability of such convergence, over all multiplicities, is at most
$2^{-m}\binom{m}{k}$. For fixed $k$ this bound vanishes as $m$ grows.
It gives no estimate for standard initializations without these
hypotheses or for discrete gradient descent.

\end{document}